\documentclass{article}
\usepackage{iclr2027_conference,times}

\usepackage{hyperref}
\usepackage{url}
\usepackage{booktabs}
\usepackage{multirow}
\usepackage{amsmath,amssymb,bm}
\usepackage{enumitem}
\usepackage{pifont}
\usepackage{algorithm}
\usepackage{algpseudocode}
\usepackage{xcolor}
\usepackage{graphicx}
\usepackage{wrapfig}
\usepackage{placeins}
\usepackage{fvextra}

\title{SketchFactory: A Unified Framework for Learning and Evaluating Sketch-to-Code Generation}

\author{
{\small
Biao Liu\textsuperscript{1,2},
Qian-Wen Zhang\textsuperscript{2,*},
Guotao Liang\textsuperscript{2},
Yinghui Li\textsuperscript{2},
Di Yin\textsuperscript{2},
Xing Sun\textsuperscript{2},
Xin Geng\textsuperscript{1},
Ning Xu\textsuperscript{1,*}}
\\[3pt]
\textsuperscript{1}Southeast University
\qquad
\textsuperscript{2}Tencent Youtu Lab
\\[2pt]
\textsuperscript{*}Corresponding authors:
\texttt{cowenzhang@tencent.com},
\texttt{xning@seu.edu.cn}
}

\iclrfinalcopy
\begin{document}

\maketitle
\lhead{arXiv preprint}

\begin{abstract}
Generating runnable front-end code from hand-drawn sketches and textual requirements can accelerate interface development.
Existing work on sketch-to-code has primarily focused on benchmark development.
However, a unified framework integrating training data synthesis, task-specific evaluation, and reinforcement learning algorithm remains lacking.
To address this gap, we introduce \textsc{SketchFactory}, a pipeline that synthesizes high-quality sketch-to-code data by deriving sketches and textual requirements from rendered webpages.
We further propose an evaluation strategy that uses a vision-language model to judge rendered pages along interpretable quality dimensions, accommodating geometric imprecision in sketches.
Building on these multidimensional scores, we develop difficulty-adaptive reward reweighting (\textsc{Darr}), a reinforcement learning algorithm that shifts reward weights toward the policy's weaker dimensions based on recent dimension-wise performance.
Experiments on two benchmarks under two independent judges show that trained on \textsc{SketchFactory} data with \textsc{Darr}, our \texttt{DARR-Qwen3-8B} policy raises the overall score of its base model by $1.42$--$5.05$ points on a $0$--$10$ scale across the four benchmark--judge settings.
\end{abstract}

\begin{figure}[H]
\centering
\includegraphics[width=\linewidth]{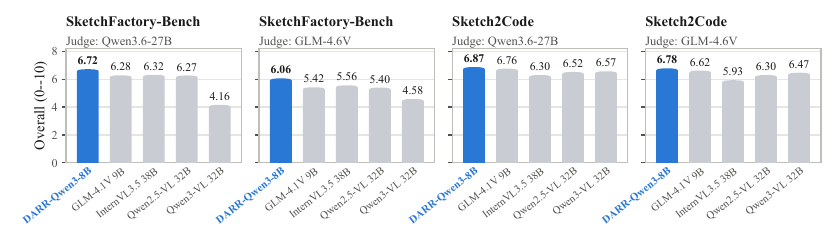}
\caption{{Overall scores on two sketch-to-code benchmarks under two independent judges.}
}
\label{fig:teaser}
\end{figure}

\section{Introduction}
\label{sec:intro}

Using vision-language models to translate visual designs into runnable front-end code can substantially reduce front-end development costs \citep{yun2024web2code,si2025design2code}.
In the early stages of design, complete visual specifications are often unavailable, and designers typically use sketches to convey page layouts without specifying other visual details \citep{huang2019swire,li2025sketch2code}.
Generating front-end interfaces directly from such sketches and brief textual requirements could further shorten development cycles.
However, sketches typically depict only the positions, sizes, and spatial arrangement of page regions, while omitting colors, typography, and textual content.
To generate runnable code from a sketch, a model should reconstruct the page structure from sparse strokes and use textual requirements to supply the missing information, 
which requires tight coupling between visual layout understanding and textual requirement grounding.

Existing research primarily focuses on reconstructing code from high-fidelity designs, a task commonly referred to as design-to-code.
Several datasets and evaluation benchmarks have been developed using webpage screenshots paired with their corresponding code \citep{si2025design2code,yun2024web2code,laurenccon2024websight,gui2025webcode2m}.
Building on these resources, researchers have improved code generation through page decomposition before generation \citep{wan2025dcgen}, data filtering based on automated feedback \citep{wu2024uicoder}, and reinforcement learning with rendering feedback \citep{lu2025webgenagent,li2025relook}.
These approaches take high-fidelity renderings with predefined colors, typography, and text as input, making the task closer to transcription.
In comparison, sketch-to-code has received considerably less attention.
\citet{li2025sketch2code} introduced a benchmark for evaluating the ability of vision-language models to convert rough hand-drawn sketches into webpage prototypes, and reported that existing models still perform poorly on this task.

Despite this progress, three key challenges remain. (1) There is a lack of scalable pipelines for generating sketch-to-code training data.
Constructing paired data requires annotators to draw sketches and engineers to implement the corresponding code, resulting in high annotation costs. (2) Existing evaluation metrics are poorly suited to sketch-to-code.
Static visual metrics inherited from design-to-code, such as block matching by bounding-box overlap, rely on close spatial correspondence between the rendered pages of the generated and reference code \citep{si2025design2code,gui2025webcode2m}.
Since hand-drawn sketches convey approximate positions, sizes, and proportions, these metrics may penalize geometric differences even when generated pages faithfully capture the intended layout. (3) Existing reinforcement learning methods for webpage code generation use fixed reward weights or separate training stages for textual and visual capabilities \citep{lu2025webgenagent,li2025relook}.
These approaches do not adapt to uneven progress across reward dimensions during training.

To address these challenges, we propose \textsc{SketchFactory}, an integrated framework encompassing data construction, evaluation, and training, illustrated in Figure~\ref{fig:framework-overview}.
For data construction, we render existing webpage code and derive sketches and textual requirements from the resulting pages.
Each sketch combines edge detection on the rendering with text-line and image-region geometry read from the document object model (DOM).
Each line of text is replaced with a sinusoidal curve that carries no semantic content, preserving layout information while preventing text leakage.
For evaluation, we replace static pixel-level similarity metrics with a vision-language model that jointly examines the rendered reference and predicted pages and assigns separate scores along multiple interpretable dimensions.
For training, we introduce \emph{difficulty-adaptive reward reweighting} (\textsc{Darr}).
\textsc{Darr} continually estimates recent performance along each evaluation dimension and assigns greater reward weights to dimensions with lower current scores,
which mitigates the imbalance across dimensions during multi-dimensional learning.
Our main contributions are as follows:
\begin{enumerate}[leftmargin=*]
\item[\ding{182}] \textbf{Data Construction and Benchmark.} We introduce \textsc{SketchFactory}, a pipeline for synthesizing consistent (sketch, requirement, code) training triplets from rendered webpages.
We also construct and release \textsc{SketchFactory-Bench}, a manually annotated benchmark comprising 414 samples with human-drawn sketches, to evaluate transfer from synthetic to real sketches.

\item[\ding{183}] \textbf{Training Strategy.} We propose \textsc{Darr}, which replaces fixed reward weights with weights derived from the policy's own recent performance, shifting reward toward the dimensions on which it currently scores lowest, which alleviates the imbalance across multiple dimensions.

\item[\ding{184}] \textbf{Experimental Evaluation.} Across two benchmarks and two independent judges, \textsc{Darr} consistently outperforms fixed-weight training with fewer optimization steps.
As summarized in Figure~\ref{fig:teaser}, our \textsc{Darr}-trained 8B policy surpasses open-source models.
\end{enumerate}

\section{Related Work}
\label{sec:related}

\subsection{Data and Benchmarks for Visual Code Generation}
\label{sec:related:web}

Research on visual code generation has largely focused on high-fidelity webpage screenshots.
Design2Code benchmarks screenshot-to-code generation on real webpages \citep{si2025design2code}, while WebSight and WebCode2M provide synthetic and real-world screenshot--code pairs for training \citep{laurenccon2024websight,gui2025webcode2m}.
Web2Code combines instruction-tuning data with an evaluation framework for webpage understanding and code generation \citep{yun2024web2code}.
These resources support reconstruction from detailed visual specifications but do not directly provide sketch-conditioned training data.

Sketch2Code extends evaluation to hand-drawn sketches, covering both direct generation and interactive refinement through user feedback \citep{li2025sketch2code}.
Its focus is on assessing existing models rather than developing a training framework.
Our work complements this benchmark with a pipeline that derives aligned sketches and textual requirements from rendered webpages, together with a manually annotated benchmark for evaluating transfer to human-drawn sketches.

\subsection{Visual Evaluation and Reinforcement Learning}
\label{sec:related:rl}

Evaluation of generated webpages includes both static similarity metrics and model-based judgments.
Design2Code measures visual fidelity through element matching \citep{si2025design2code}, whereas Web2Code uses a multimodal judge to assess rendered pages across ten visual criteria \citep{yun2024web2code}.
We build on multidimensional visual assessment for sketch-to-code, where geometric imprecision makes close spatial matching an imperfect measure of whether the intended layout is preserved.

Visual feedback also supports reinforcement learning.
WebGen-Agent uses screenshot and GUI-agent feedback for step-level optimization \citep{lu2025webgenagent}, while ReLook incorporates a multimodal critic into an iterative generation and refinement process \citep{li2025relook}.
Beyond webpage generation, dynamic reward weighting has been studied for exploring objective trade-offs in multi-objective alignment \citep{lu2025dynamicweighting}.
Our focus is on uneven learning across visual reward dimensions.
\textsc{Darr} adjusts reward weights according to recent dimension-wise performance.

\section{Preliminaries}
\label{sec:prelim}

We first introduce the notation for the sketch-to-code generation setting.
Consider an input instance consisting of a sketch image $\bm{s}$ and an associated requirement description $\bm{q}$, where $\bm{s} \in \mathcal{S}$ is an image over a pixel space and $\bm{q} \in \mathcal{Q}$, together with the target code $\bm{y} \in \mathcal{Y}$, are token sequences over a vocabulary $\mathcal{V}$.
Specifically, $\bm{q} = (q^1, q^2, \ldots, q^{m})$ and $\bm{y} = (y^1, y^2, \ldots, y^{n})$, where $q^j, y^j \in \mathcal{V}$ and $m, n$ are the lengths of the requirement and the code, respectively.
The training examples are i.i.d. drawn from the distribution $p(\bm{s}, \bm{q}, \bm{y}^*)$, where $\bm{y}^*$ denotes the reference implementation.

We therefore introduce a deterministic rendering operator $\mathcal{G}: \mathcal{Y} \to \mathcal{I}$ that maps a code sequence to an image in a rendering space $\mathcal{I}$.
The objective is to learn a policy $\pi_\theta$ that generates code maximizing an expected reward that measures the similarity between the rendered prediction and the rendered reference webpages, with KL divergence regularization:
\begin{equation}
\label{eq:sketch_rl}
\begin{aligned}
\mathcal{R}(\theta)
={}
\mathbb{E}_{\substack{
(\bm{s}, \bm{q}, \bm{y}^*) \sim p(\bm{s}, \bm{q}, \bm{y}^*),\\
\bm{y} \sim \pi_\theta(\cdot \mid \bm{s}, \bm{q})
}}
\!\left[r\bigl(\mathcal{G}(\bm{y}^*), \mathcal{G}(\bm{y})\bigr)\right]
- \lambda D_{\text{KL}}\!\left(
\pi_\theta(\cdot \mid \bm{s}, \bm{q})
\,\|\, \pi_\text{ref}(\cdot \mid \bm{s}, \bm{q})
\right),
\end{aligned}
\end{equation}
where $r(\cdot,\cdot)$ denotes the reward function used to evaluate the visual similarity between the rendered pages, $\lambda$ is the KL divergence regularization coefficient, and $\pi_\text{ref}$ is the reference policy.

\paragraph{Multi-dimensional reward.}
The quality of generated webpages is typically evaluated across multiple dimensions, including visual structure, aesthetics, and content fidelity.
Accordingly, we represent the reward as a vector in which each entry is the score of one dimension,
\begin{equation}
\label{eq:reward_vector}
\bm{r} = \bigl(r_1, r_2, \ldots, r_K\bigr) \in [0, r_{\max}]^{K},
\qquad
\bm{r} = \Phi\bigl(\mathcal{G}(\bm{y}^*), \mathcal{G}(\bm{y})\bigr),
\end{equation}
where $\Phi$ scores a rendered pair along $K$ interpretable \emph{dimensions} of visual quality and $r_{\max}$ is the maximum attainable score per dimension.
The specific settings of $\Phi$, $K$, and $r_{\max}$ are described in Section~\ref{sec:exp:setup}.
To optimize the policy, the score vector must be reduced to a scalar reward.
Common practice assigns each dimension a preset weight reflecting its importance,
\begin{equation}
\label{eq:fixed_reward}
r_{\text{fixed}}
=
\sum_{k=1}^{K} \bar{w}_k \, r_k,
\qquad
\bar{w}_k \geq 0,
\quad
\sum_{k=1}^{K} \bar{w}_k = 1,
\end{equation}
where the weights $\bar{\bm{w}}$ are specified before training and held constant throughout.
Additionally, evaluating Eq.~\eqref{eq:reward_vector} requires successful code extraction and rendering.
We write $\xi \in \{0,1\}$ for the indicator that all steps succeed, and define the reward of an invalid rollout to be zero.
\section{Method}
\label{sec:method}

\begin{figure*}[t]
\centering
\includegraphics[width=\textwidth,trim=0 40 0 0,clip]{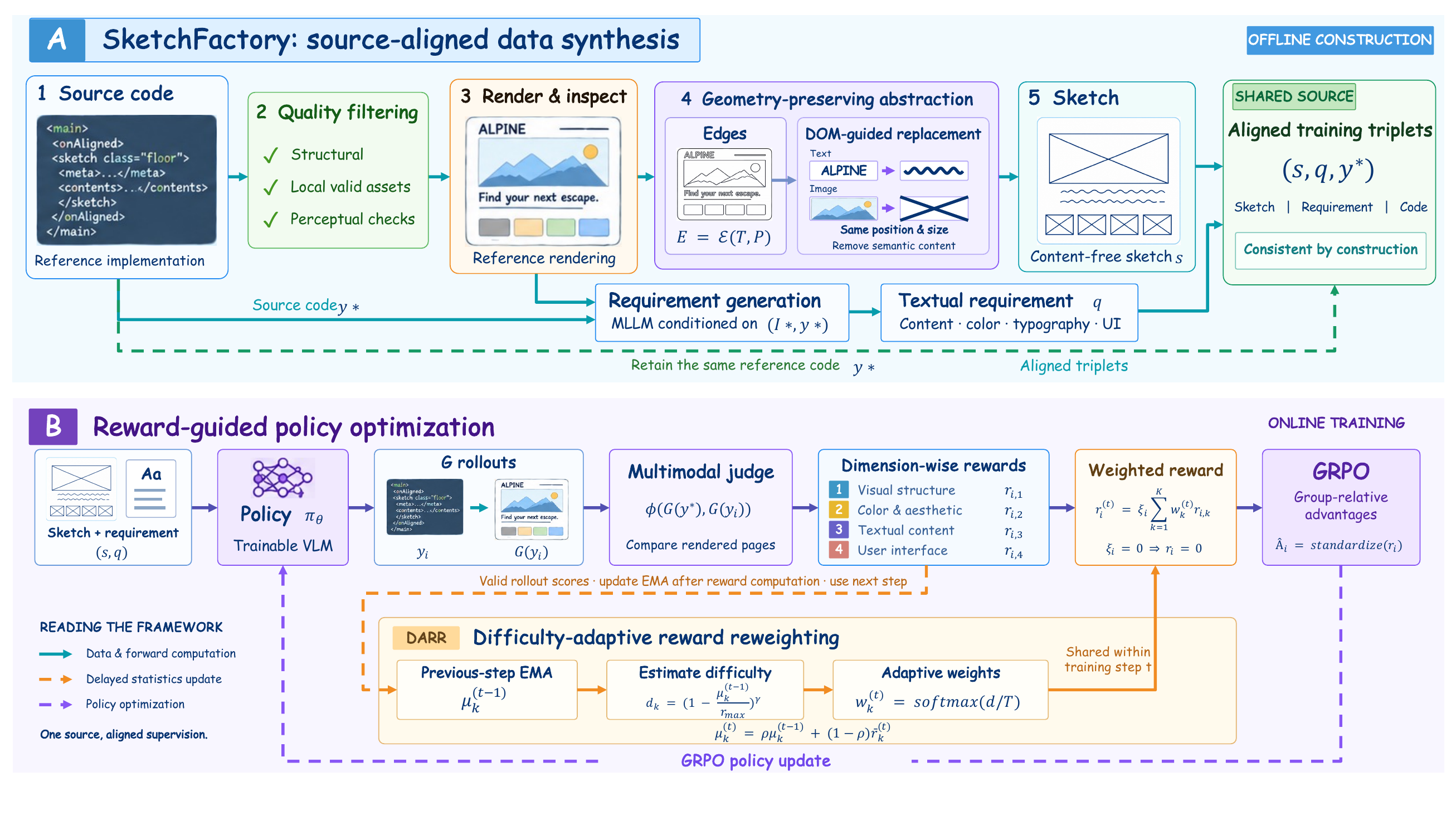}
\caption{{Overview of \textsc{SketchFactory} and difficulty-adaptive reward reweighting (\textsc{Darr}).}}
\label{fig:framework-overview}
\end{figure*}

Figure~\ref{fig:framework-overview} summarizes the framework, which comprises data synthesis and a training strategy.
Data synthesis takes the source code of an existing webpage and derives both a sketch and a textual requirement from it (Section~\ref{sec:method:factory}).
Because all three components originate from the same source, the resulting triplets are consistent without manual annotation, and the code serves directly as the reference target.
The training strategy then optimizes the policy on these triplets with reinforcement learning (Section~\ref{sec:method:darr}).
A multimodal judge scores each rollout along $K$ dimensions, and \textsc{Darr} tracks the recent score of every dimension to reweight them before aggregation, directing reward toward the dimensions the policy currently handles worst.

\subsection{SketchFactory: Automated Training-Data Synthesis}
\label{sec:method:factory}

Manual construction of training triplets $(\bm{s}, \bm{q}, \bm{y}^*)$ requires both sketch annotation and code implementation, with additional effort to ensure their consistency.
\textsc{SketchFactory} instead derives the sketch and textual requirement from the source code $\bm{y}^*$ of an existing webpage and its rendering, aligning all three components through a shared source.

Sketch synthesis begins with the reference webpage code $\bm{y}^*$.
We render it to obtain $\bm{I}^* = \mathcal{G}(\bm{y}^*)$, and simultaneously query the live document object model (DOM) for the geometry of two element classes: the set of \emph{text-line rectangles} $\mathcal{T} = \{\bm{t}_1, \ldots, \bm{t}_{|\mathcal{T}|}\}$ and the set of \emph{image rectangles} $\mathcal{P} = \{\bm{p}_1, \ldots, \bm{p}_{|\mathcal{P}|}\}$, where each rectangle is a tuple $(x, y, w, h)$ in page coordinates.

The sketch is then produced by a three-step transform.
First, an edge detector $\mathcal{E}$ extracts the structural contours of the rendering,
\begin{equation}
\label{eq:edges}
\bm{E} = \mathcal{E}(\bm{I}^*) \in \{0,1\}^{H \times W},
\end{equation}
which preserves borders, separators, and block boundaries.
Second, the regions occupied by $\mathcal{T}$ and $\mathcal{P}$ are cleared and replaced by content-free placeholders to remove textual and image content while retaining spatial information.
Each text line $\bm{t} = (x,y,w,h)$ is replaced by a sinusoid whose geometry scales with the line height,
\begin{equation}
\label{eq:sine}
f_{\bm{t}}(u)
= y + \frac{h}{2}
+ a(h)\,\sin\!\left(\frac{2\pi (u - x)}{\ell(h)}\right),
\qquad u \in [x, x+w],
\end{equation}
where the amplitude $a(h)$, wavelength $\ell(h)$, and stroke width are monotone in $h$.
This preserves the position, extent, and visual weight of a text line while removing its semantic content.
Each image region $\bm{p}$ is replaced by a filled rectangle outlined with diagonals.
Finally, the composed result is rendered as black strokes on a white canvas to yield the sketch $\bm{s}$.


Although the synthesized sketch preserves spatial structure, it omits the textual content and visual details needed to fully specify the reference implementation.
To provide these missing specifications, we generate the textual requirement $\bm{q}$ using a multimodal model conditioned on both the rendering and the reference webpage code,
\begin{equation}
\label{eq:requirement}
\bm{q} \sim \pi_{\text{desc}}\bigl(\cdot \mid \bm{I}^*, \bm{y}^*\bigr).
\end{equation}
Conditioning on $\bm{y}^*$ in addition to $\bm{I}^*$ enables precise specification of properties that may be ambiguous in the rendering.
In addition to aligning sketches and requirements with their source code, the pipeline filters reference webpages to ensure that they provide reproducible and visually valid reward targets.
Structural and perceptual filtering are applied in sequence.
Structural filtering removes webpage code samples that reference remote or missing assets, which can compromise rendering reproducibility.
Perceptual filtering uses a multimodal model to exclude pages with substantial visual defects, including broken images, collapsed layouts, minimal content, and blocking interstitials.

\begin{algorithm}[t]
  \caption{One \textsc{Darr} training step}
  \label{alg:darr}
  \begin{algorithmic}[1]
  \Require moving average $\bm{\mu}^{(\tau-1)}$, step index $\tau$
  \State $d_k \gets 1 - \mu_k^{(\tau-1)}/r_{\max}$ for all $k$
    \Comment{difficulty, Eq.~\eqref{eq:difficulty}}
  \State $\bm{w}^{(\tau)} \gets \textsc{Softmax}_T(\bm{d})$
    \Comment{Eq.~\eqref{eq:softmax}}
  \State sample $\{\bm{y}_i\}_{i=1}^{G} \sim \pi_\theta(\cdot \mid \bm{s}, \bm{q})$
  \For{each rollout $i$}
    \State extract code from $\bm{y}_i$, render $\mathcal{G}(\bm{y}_i)$, evaluate
           $\bm{r}_i = \Phi(\mathcal{G}(\bm{y}^*), \mathcal{G}(\bm{y}_i))$
    \State $\xi_i \gets 0$ if any step failed, else $\xi_i \gets 1$
    \State $r_i \gets \xi_i \cdot \langle \bm{w}^{(\tau)}, \bm{r}_i \rangle$
      \Comment{Eq.~\eqref{eq:darr_reward}}
  \EndFor
  \State update $\theta$ by GRPO on $\{r_i\}_{i=1}^{G}$
    \Comment{standard GRPO update}
  \State $\mu_k^{(\tau)} \gets \rho\,\mu_k^{(\tau-1)} + (1-\rho)\,\bar{r}_k^{(\tau)}$
    \Comment{after rewards, Eqs.~\eqref{eq:batch_mean}--\eqref{eq:ema}}
  \end{algorithmic}
  \end{algorithm}

\subsection{Difficulty-Adaptive Reward Reweighting}
\label{sec:method:darr}

Existing training approaches typically rely on manually specified reward weights or separate training stages to develop different capabilities, without adapting reward allocation to dimension-wise performance during training.
\textsc{Darr} instead estimates a step-dependent weight vector $\bm{w}^{(\tau)}$ from recent evaluation scores, assigning greater weight to lower-scoring dimensions.

To estimate dimension-wise performance, we aggregate evaluation scores from valid rollouts at each training step.
Let $\tau$ index training steps and let $\mathcal{B}^{(\tau)}$ denote the set of rollouts at step $\tau$ with $\xi_i = 1$.
The mean score of dimension $k$ over the valid rollouts of the step is
\begin{equation}
\label{eq:batch_mean}
\bar{r}_k^{(\tau)}
=
\frac{1}{|\mathcal{B}^{(\tau)}|}
\sum_{i \in \mathcal{B}^{(\tau)}} r_{i,k}.
\end{equation}
Step-level performance estimates are subject to variation in input batches and policy sampling.
We therefore maintain an exponential moving average per dimension,
\begin{equation}
\label{eq:ema}
\mu_k^{(\tau)}
=
\rho\, \mu_k^{(\tau-1)}
+ (1-\rho)\, \bar{r}_k^{(\tau)},
\qquad \rho \in (0,1),
\end{equation}
initialized from the first step.
Using the smoothed performance estimates, we define the difficulty of dimension $k$ as
\begin{equation}
\label{eq:difficulty}
d_k^{(\tau)}
=
1 - \frac{\mu_k^{(\tau)}}{r_{\max}}.
\end{equation}
Lower smoothed scores correspond to higher estimated difficulty.
The resulting difficulty estimates are mapped to reward weights through a temperature-controlled softmax,
\begin{equation}
\label{eq:softmax}
w_k^{(\tau)}
=
\frac{\exp\bigl(d_k^{(\tau)} / T\bigr)}
     {\sum_{j=1}^{K} \exp\bigl(d_j^{(\tau)} / T\bigr)},
\end{equation}
where the temperature $T > 0$ controls weight concentration.
As $T \to 0$, weights concentrate on dimensions with maximal estimated difficulty.
As $T \to \infty$, the weights converge to $1/K$.

These weights determine the scalar reward of rollout $i$ at step $\tau$,
\begin{equation}
\label{eq:darr_reward}
r_i^{(\tau)}
=
\xi_i \cdot \sum_{k=1}^{K} w_k^{(\tau)} r_{i,k},
\end{equation}
For a group of $G$ rollouts generated from the same input, GRPO computes the advantage of rollout $i$ by standardizing its reward within the group,
\begin{equation}
\label{eq:grpo_adv}
\hat{A}_i^{(\tau)}
=
\frac{r_i^{(\tau)} - \operatorname{mean}\bigl(\{r_j^{(\tau)}\}_{j=1}^{G}\bigr)}
     {\operatorname{std}\bigl(\{r_j^{(\tau)}\}_{j=1}^{G}\bigr) + \varepsilon},
\end{equation}
where $\varepsilon > 0$ ensures numerical stability.
The same advantage is assigned to all tokens in the rollout, and the policy is optimized using the standard GRPO objective~\citep{shao2024deepseekmath}.
To ensure that rewards within each training step are evaluated under a common aggregation function, reward computation and statistical updates follow two ordering constraints.
First, $\bm{w}^{(\tau)}$ is computed from $\bm{\mu}^{(\tau-1)}$ and shared across all rollouts at step $\tau$.
Thus, current rollouts do not affect their own reward weights, and group standardization compares rewards under a common aggregation function.
Second, the moving average is updated only after all rewards at step $\tau$ have been computed.
The resulting statistics are used for subsequent weight updates.
Algorithm~\ref{alg:darr} summarizes one step.


\section{Experiments}
\label{sec:exp}


\subsection{Experimental Setup}
\label{sec:exp:setup}

We crawl HTML code from public web design websites and render each page to obtain its corresponding image.
We then apply rule-based quality filters to remove samples with missing images, abnormal overlays, rendering failures, and other defects.
After applying the synthesis and filtering pipeline described in Section~\ref{sec:method:factory}, we obtain approximately $20{,}000$ training samples.

To evaluate the quality of our synthetic data, we sample an additional $400$ webpages held out from training to construct \textsc{SketchFactory-Bench}.
Twelve annotators first assess these webpages manually, retaining $348$ that pass the quality review, and then create sketch annotations for the retained samples.
This process yields $414$ sketch--webpage pairs in total, as $66$ webpages receive a second independent sketch annotation.
The benchmark therefore captures variation in human sketching styles while using the original webpage code as the reference implementation.
We further evaluate on Sketch2Code~\citep{li2025sketch2code}, an external benchmark of $731$ sketches drawn by $21$ annotators over $484$ webpages sourced from the C4 validation set by \citet{si2025design2code}.
Appendix~\ref{sec:appendix:cases} compares the inputs of the two benchmarks side by side.

To automatically evaluate the quality of generated webpages, we use VLM-as-judge to compare each generated rendering against its reference using the criteria summarized in Appendix Table~\ref{tab:evaluation-dimensions}.
The full evaluation prompts are provided in Appendix~\ref{sec:appendix:judge-prompt}.
The judge assigns a score from $0$ to $10$ to each of the ten criteria.
The overall score is the equally weighted mean of the four dimension scores.
\texttt{Qwen3.6-27B} provides training rewards and serves as one evaluation judge.
We additionally evaluate all models with \texttt{GLM-4.6V} to examine whether improvements persist under a different evaluator.
Both judges use temperature $0$. 
We train \texttt{Qwen2.5-VL-7B-Instruct}\footnote{\url{https://huggingface.co/Qwen/Qwen2.5-VL-7B-Instruct}} and \texttt{Qwen3-VL-8B-Instruct}\footnote{\url{https://huggingface.co/Qwen/Qwen3-VL-8B-Instruct}}.
Detailed training configurations are provided in Table~\ref{tab:training-configurations} in the appendix.
Detailed sketch-synthesis and inference configurations are provided in Appendix~\ref{sec:appendix:training-config}.

\subsection{Main Results}
\label{sec:exp:main}

\begin{table}[t]
\centering
\caption{Per-dimension and overall scores ($0$--$10$) under the \textbf{Qwen3.6-27B} judge. $r_1$ visual structure, $r_2$ color \& aesthetic, $r_3$ textual content, $r_4$ user interface; \textbf{Ov} is the equally weighted mean of the four dimension scores.}
\label{tab:main-qwen}
\small
\setlength{\tabcolsep}{2.6pt}
\begin{tabular}{llcccccc@{\hskip 8pt}ccccc}
\toprule
& & & \multicolumn{5}{c}{SketchFactory-Bench} & \multicolumn{5}{c}{Sketch2Code} \\
\cmidrule(lr){4-8}\cmidrule(lr){9-13}
Family & Model & Size & $r_1$ & $r_2$ & $r_3$ & $r_4$ & \textbf{Ov} & $r_1$ & $r_2$ & $r_3$ & $r_4$ & \textbf{Ov} \\
\midrule
\multirow{2}{*}{LLaVA-1.5} & \texttt{llava-1.5-7b} & 7B & 0.27 & 0.33 & 0.80 & 0.28 & 0.42 & 0.72 & 1.23 & 1.93 & 0.71 & 1.15 \\
 & \texttt{llava-1.5-13b} & 13B & 0.76 & 1.08 & 1.72 & 0.75 & 1.08 & 0.79 & 1.22 & 2.06 & 0.73 & 1.20 \\
\midrule
\multirow{4}{*}{LLaVA-NeXT} & \texttt{v1.6-mistral-7b} & 7B & 1.47 & 2.39 & 2.80 & 1.69 & 2.09 & 1.88 & 2.29 & 3.98 & 2.16 & 2.58 \\
 & \texttt{llama3-next-8b} & 8B & 1.40 & 2.26 & 3.16 & 1.81 & 2.16 & 1.35 & 1.94 & 3.23 & 1.55 & 2.02 \\
 & \texttt{v1.6-vicuna-13b} & 13B & 0.00 & 0.00 & 0.01 & 0.00 & 0.01 & 0.05 & 0.21 & 0.16 & 0.05 & 0.12 \\
 & \texttt{v1.6-34b} & 34B & 0.05 & 0.24 & 0.05 & 0.03 & 0.09 & 0.82 & 1.17 & 1.38 & 0.87 & 1.06 \\
\midrule
LLaVA-OV & \texttt{ov-qwen2-7b} & 7B & 1.72 & 2.18 & 3.16 & 1.76 & 2.21 & 2.63 & 3.46 & 4.84 & 2.83 & 3.44 \\
\midrule
\multirow{2}{*}{Gemma-3-it} & \texttt{gemma-3-12b-it} & 12B & 3.04 & 3.85 & 6.31 & 3.32 & 4.13 & 4.09 & 5.18 & 7.12 & 4.36 & 5.19 \\
 & \texttt{gemma-3-27b-it} & 27B & 5.67 & 5.53 & 6.92 & 5.28 & 5.85 & 5.99 & 6.06 & 7.38 & 5.67 & 6.27 \\
\midrule
\multirow{3}{*}{InternVL3.5} & \texttt{InternVL3.5-8B} & 8B & 5.12 & 6.11 & 7.04 & 5.35 & 5.91 & 5.24 & 6.18 & 7.35 & 5.30 & 6.02 \\
 & \texttt{InternVL3.5-14B} & 14B & 5.32 & 5.98 & 7.01 & 5.44 & 5.94 & 5.55 & 6.19 & 7.30 & 5.51 & 6.14 \\
 & \texttt{InternVL3.5-38B} & 38B & 5.98 & 6.21 & \underline{7.37} & 5.71 & 6.32 & 5.75 & 6.32 & 7.47 & 5.65 & 6.30 \\
\midrule
\multirow{2}{*}{Qwen2.5-VL} & \texttt{Qwen2.5-VL-7B} & 7B & 3.60 & 5.07 & 6.16 & 4.15 & 4.74 & 4.45 & 6.06 & 7.05 & 4.70 & 5.57 \\
 & \texttt{Qwen2.5-VL-32B} & 32B & 5.96 & 6.09 & 7.29 & 5.73 & 6.27 & 6.11 & 6.50 & 7.49 & 5.97 & 6.52 \\
\midrule
\multirow{2}{*}{Qwen3-VL} & \texttt{Qwen3-VL-8B} & 8B & 1.45 & 2.08 & 1.75 & 1.38 & 1.67 & 4.90 & 5.78 & 6.16 & 4.95 & 5.45 \\
 & \texttt{Qwen3-VL-32B} & 32B & 4.04 & 4.38 & 4.49 & 3.74 & 4.16 & 6.23 & 6.78 & 7.29 & 5.99 & 6.57 \\
\midrule
GLM-4.1V & \texttt{GLM-4.1V-9B-Think} & 9B & \underline{6.02} & 6.44 & 6.77 & \underline{5.90} & 6.28 & \textbf{6.39} & 6.97 & 7.46 & \textbf{6.21} & 6.76 \\
\midrule\midrule
\multicolumn{13}{l}{\emph{Ours: GRPO on \textsc{SketchFactory} data}} \\
\multirow{3}{*}{Qwen2.5-VL-7B} & base (no RL) & 7B & 3.60 & 5.07 & 6.16 & 4.15 & 4.74 & 4.45 & 6.06 & 7.05 & 4.70 & 5.57 \\
 & \quad + GRPO, fixed weight & 7B & 5.30 & 6.54 & 7.22 & 5.42 & 6.12 & 5.61 & 6.90 & 7.44 & 5.63 & 6.39 \\
 & \quad + GRPO, \textbf{\textsc{Darr}} & 7B & 5.76 & 6.92 & \textbf{7.51} & 5.81 & \underline{6.50} & 6.06 & 7.22 & \textbf{7.71} & 6.05 & 6.76 \\
\cmidrule(lr){1-13}
\multirow{3}{*}{Qwen3-VL-8B} & base (no RL) & 8B & 1.45 & 2.08 & 1.75 & 1.38 & 1.67 & 4.90 & 5.78 & 6.16 & 4.95 & 5.45 \\
 & \quad + GRPO, fixed weight & 8B & 5.82 & \underline{6.95} & 6.89 & 5.71 & 6.34 & 6.21 & \underline{7.26} & 7.60 & 6.18 & \underline{6.81} \\
 & \quad + GRPO, \textbf{\textsc{Darr}} & 8B & \textbf{6.33} & \textbf{7.25} & 7.23 & \textbf{6.07} & \textbf{6.72} & \underline{6.31} & \textbf{7.32} & \underline{7.64} & \underline{6.20} & \textbf{6.87} \\
\bottomrule
\end{tabular}
\end{table}

\begin{table}[t]
\centering
\caption{Per-dimension and overall scores ($0$--$10$) under the \textbf{GLM-4.6V} judge. $r_1$ visual structure, $r_2$ color \& aesthetic, $r_3$ textual content, $r_4$ user interface; \textbf{Ov} is the equally weighted mean of the four dimension scores.}
\label{tab:main-glm}
\small
\setlength{\tabcolsep}{2.6pt}
\begin{tabular}{llcccccc@{\hskip 8pt}ccccc}
\toprule
& & & \multicolumn{5}{c}{SketchFactory-Bench} & \multicolumn{5}{c}{Sketch2Code} \\
\cmidrule(lr){4-8}\cmidrule(lr){9-13}
Family & Model & Size & $r_1$ & $r_2$ & $r_3$ & $r_4$ & \textbf{Ov} & $r_1$ & $r_2$ & $r_3$ & $r_4$ & \textbf{Ov} \\
\midrule
\multirow{2}{*}{LLaVA-1.5} & \texttt{llava-1.5-7b} & 7B & 0.05 & 0.04 & 0.21 & 0.04 & 0.08 & 0.18 & 0.15 & 0.40 & 0.13 & 0.21 \\
 & \texttt{llava-1.5-13b} & 13B & 0.29 & 0.30 & 0.58 & 0.25 & 0.35 & 0.25 & 0.22 & 0.62 & 0.18 & 0.32 \\
\midrule
\multirow{4}{*}{LLaVA-NeXT} & \texttt{v1.6-mistral-7b} & 7B & 0.92 & 1.02 & 1.40 & 0.79 & 1.03 & 0.80 & 0.71 & 1.45 & 0.64 & 0.90 \\
 & \texttt{llama3-next-8b} & 8B & 0.75 & 0.84 & 1.12 & 0.66 & 0.84 & 0.68 & 0.66 & 1.24 & 0.55 & 0.78 \\
 & \texttt{v1.6-vicuna-13b} & 13B & 0.00 & 0.00 & 0.00 & 0.00 & 0.00 & 0.02 & 0.03 & 0.04 & 0.02 & 0.03 \\
 & \texttt{v1.6-34b} & 34B & 0.02 & 0.01 & 0.01 & 0.01 & 0.01 & 0.36 & 0.37 & 0.54 & 0.29 & 0.39 \\
\midrule
LLaVA-OV & \texttt{ov-qwen2-7b} & 7B & 0.95 & 1.04 & 1.47 & 0.83 & 1.07 & 1.41 & 1.43 & 2.32 & 1.15 & 1.58 \\
\midrule
\multirow{2}{*}{Gemma-3-it} & \texttt{gemma-3-12b-it} & 12B & 2.82 & 2.64 & 3.67 & 2.47 & 2.90 & 3.85 & 3.76 & 5.36 & 3.56 & 4.13 \\
 & \texttt{gemma-3-27b-it} & 27B & 5.06 & 4.52 & 5.48 & 4.64 & 4.93 & 5.83 & 5.49 & 6.92 & 5.46 & 5.93 \\
\midrule
\multirow{3}{*}{InternVL3.5} & \texttt{InternVL3.5-8B} & 8B & 4.60 & 4.55 & 5.36 & 4.34 & 4.71 & 5.36 & 5.21 & 6.52 & 5.08 & 5.54 \\
 & \texttt{InternVL3.5-14B} & 14B & 4.91 & 4.70 & 5.44 & 4.57 & 4.91 & 5.43 & 5.20 & 6.67 & 5.13 & 5.61 \\
 & \texttt{InternVL3.5-38B} & 38B & 5.55 & 5.29 & \underline{6.16} & 5.23 & 5.56 & 5.78 & 5.57 & 6.87 & 5.52 & 5.93 \\
\midrule
\multirow{2}{*}{Qwen2.5-VL} & \texttt{Qwen2.5-VL-7B} & 7B & 3.37 & 3.38 & 4.03 & 3.07 & 3.46 & 4.68 & 4.81 & 5.96 & 4.34 & 4.95 \\
 & \texttt{Qwen2.5-VL-32B} & 32B & 5.39 & 5.11 & 6.01 & 5.07 & 5.40 & 6.17 & 5.97 & 7.16 & 5.89 & 6.30 \\
\midrule
\multirow{2}{*}{Qwen3-VL} & \texttt{Qwen3-VL-8B} & 8B & 1.36 & 1.39 & 1.51 & 1.30 & 1.39 & 5.13 & 5.15 & 5.86 & 4.94 & 5.27 \\
 & \texttt{Qwen3-VL-32B} & 32B & 4.61 & 4.49 & 4.82 & 4.42 & 4.58 & 6.39 & 6.26 & 7.09 & 6.14 & 6.47 \\
\midrule
GLM-4.1V & \texttt{GLM-4.1V-9B-Think} & 9B & 5.44 & 5.25 & 5.78 & 5.22 & 5.42 & \underline{6.49} & 6.47 & 7.19 & \underline{6.31} & 6.62 \\
\midrule\midrule
\multicolumn{13}{l}{\emph{Ours: GRPO on \textsc{SketchFactory} data}} \\
\multirow{3}{*}{Qwen2.5-VL-7B} & base (no RL) & 7B & 3.37 & 3.38 & 4.03 & 3.07 & 3.46 & 4.68 & 4.81 & 5.96 & 4.34 & 4.95 \\
 & \quad + GRPO, fixed weight & 7B & 5.08 & 5.11 & 5.75 & 4.83 & 5.19 & 6.11 & 6.16 & 7.17 & 5.83 & 6.32 \\
 & \quad + GRPO, \textbf{\textsc{Darr}} & 7B & 5.17 & 5.33 & 5.80 & 5.00 & 5.33 & 6.27 & 6.31 & 7.22 & 5.98 & 6.44 \\
\cmidrule(lr){1-13}
\multirow{3}{*}{Qwen3-VL-8B} & base (no RL) & 8B & 1.36 & 1.39 & 1.51 & 1.30 & 1.39 & 5.13 & 5.15 & 5.86 & 4.94 & 5.27 \\
 & \quad + GRPO, fixed weight & 8B & \underline{5.73} & \underline{5.65} & 6.10 & \underline{5.48} & \underline{5.74} & 6.48 & \underline{6.52} & \underline{7.35} & 6.24 & \underline{6.65} \\
 & \quad + GRPO, \textbf{\textsc{Darr}} & 8B & \textbf{6.05} & \textbf{6.01} & \textbf{6.36} & \textbf{5.83} & \textbf{6.06} & \textbf{6.67} & \textbf{6.63} & \textbf{7.43} & \textbf{6.40} & \textbf{6.78} \\
\bottomrule
\end{tabular}
\end{table}

\paragraph{Overall performance.}
Tables~\ref{tab:main-qwen} and~\ref{tab:main-glm} compare our trained policies with open-source vision-language models under \texttt{Qwen3.6-27B} and \texttt{GLM-4.6V}, respectively.
\texttt{DARR-Qwen3-8B} ranks first on both benchmarks under both judges.
On \textsc{SketchFactory-Bench}, it obtains overall scores of $6.72$ and $6.06$ under \texttt{Qwen3.6-27B} and \texttt{GLM-4.6V}, outperforming \texttt{InternVL3.5-38B} by $0.40$ and $0.50$ points.
On Sketch2Code, it scores $6.87$ and $6.78$, surpassing \texttt{Qwen3-VL-32B} by $0.30$ and $0.31$ points.
These results demonstrate that our trained 8B policy can outperform evaluated open-source models with substantially larger parameter counts.

\paragraph{Effect of \textsc{SketchFactory} training.}
GRPO training consistently improves both policy backbones over their instruction-tuned base models, regardless of the reward-weighting strategy, benchmark, or judge.
Here fixed-weight GRPO refers to Eq.~\eqref{eq:fixed_reward} with uniform weights $\bar{w}_k = 1/K$, the default in the absence of prior knowledge about dimension importance.
For \texttt{Qwen2.5-VL-7B}, fixed-weight GRPO yields gains of $0.82$--$1.73$ points across the four benchmark--judge combinations, while \textsc{Darr} yields gains of $1.19$--$1.87$ points.
The improvements are larger for \texttt{Qwen3-VL-8B}, fixed-weight GRPO gains $1.36$--$4.67$ points, and \textsc{Darr} gains $1.42$--$5.05$ points.
Consistent gains on both the human-drawn \textsc{SketchFactory-Bench} and the external Sketch2Code benchmark demonstrate that training on our synthetic data transfers beyond the training distribution.

\paragraph{Benefit of adaptive reward weighting.}
Holding the training data and policy backbone fixed, \textsc{Darr} outperforms fixed-weight GRPO in all settings.
Under \texttt{Qwen3.6-27B}, \textsc{Darr} improves \textsc{SketchFactory-Bench} and Sketch2Code by $0.38$ and $0.37$ points for \texttt{Qwen2.5-VL-7B}, and by $0.38$ and $0.06$ points for \texttt{Qwen3-VL-8B}.
Under \texttt{GLM-4.6V}, the corresponding gains are $0.14$ and $0.12$ points for \texttt{Qwen2.5-VL-7B}, and $0.32$ and $0.13$ points for \texttt{Qwen3-VL-8B}.
The consistent gains under \texttt{GLM-4.6V}, a judge never used to provide training rewards, indicate that \textsc{Darr} improves webpage quality rather than overfitting to the reward model.
Averaging the two judges' per-sample scores and clustering sketches by their reference webpage, all four backbone--benchmark improvements remain significant after Holm correction; Appendix~\ref{sec:appendix:significance} reports the paired tests and confidence intervals.

\subsection{Dimension-wise Analysis}
\label{sec:exp:imbalance}

\begin{figure}[t]
\centering
\includegraphics[width=0.9\linewidth]{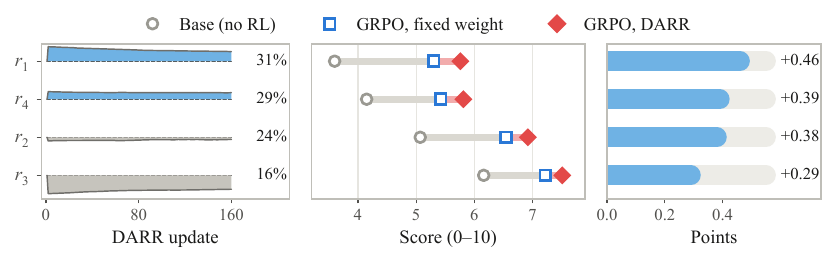}
    \caption{
    Dimension-wise behavior of \textsc{Darr} for \texttt{Qwen2.5-VL-7B} under the \texttt{Qwen3.6-27B} judge, from left to right: (a) reward weight over training, shown as the deviation from the uniform $25\%$, blue above and gray below;
    (b) per-dimension score of the base policy, fixed-weight GRPO, and \textsc{Darr} on \textsc{SketchFactory-Bench};
    (c) the resulting \textsc{Darr} gain over fixed weighting.}
\label{fig:dimension-gains}
\end{figure}

Under fixed weighting, the policy can raise its overall score by first improving the dimensions it finds easy while neglecting the harder ones, which leaves learning unbalanced across dimensions.
For \texttt{Qwen2.5-VL-7B}, textual content indeed stays the highest-scoring dimension while visual structure and user interface stay the lowest, and the gap between the best and the worst dimension remains between $1.50$ and $1.87$ points, which motivates shifting reward weight toward dimensions with lower recent scores.
\textsc{Darr} mitigates this imbalance by adaptively shifting reward weight toward weaker dimensions.
A single update after the uniform initialization already moves weight toward visual structure and UI and away from textual content (Figure~\ref{fig:dimension-gains}(a)), and the allocation settles at $31.29\%$, $23.56\%$, $15.85\%$, and $29.30\%$ for $r_1$ through $r_4$.
In training reward, visual structure and UI gain $1.39$ and $1.16$ points against $0.49$ for textual content, narrowing the spread across the four dimensions from $2.94$ to $2.04$ points.
As the gap closes, the visual-structure weight falls back from its early peak of $34.51\%$ to $31.29\%$ while textual content rises from $12.95\%$ to $15.85\%$, so the allocation keeps tracking the policy's current weaknesses.

The same emphasis carries over to held-out data, where Figure~\ref{fig:dimension-gains}(b,~c) compares the two weighting strategies on \textsc{SketchFactory-Bench}.
\textsc{Darr} improves every dimension over fixed weighting, with the largest gain on visual structure, the base policy's weakest dimension, and the smallest on textual content, its strongest.
A lower reward weight therefore does not imply a lower score, because the four dimensions reinforce one another. A more faithful layout also removes failures that other criteria penalize, such as text hidden behind an overlapping element, which the judge scores under textual content as well as under visual structure. Emphasizing the weaker dimensions thus pulls the stronger ones along with them instead of trading them off.

\subsection{Transfer to Screenshot-to-Code Generation}
\label{sec:exp:iwbench}

\begin{wrapfigure}{r}{0.48\linewidth}
    \centering
    \vspace{-0.8\baselineskip}
    \includegraphics[width=\linewidth]{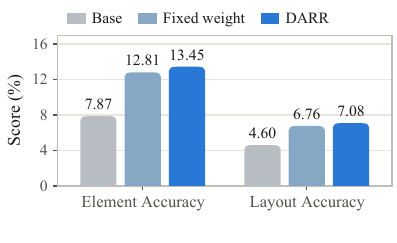}
    \caption{\textbf{IW-Bench V2 results.}}
    \label{fig:iwbench}
    \vspace{-0.8\baselineskip}
    \end{wrapfigure}
To further evaluate whether our data and method improve webpage generation beyond sketch inputs, we conduct a cross-task evaluation on the design-to-code benchmark IW-Bench V2~\citep{guo2024iwbench}.
The downloaded benchmark contains $1{,}702$ webpage screenshots paired with reference implementations; each policy receives a screenshot and a shared HTML reconstruction instruction.
We report Element Accuracy (EA), the fraction of reference DOM elements matched at a similarity threshold of $0.9$, and Layout Accuracy (LA), the normalized longest common subsequence of matched elements in DOM order.
Appendix~\ref{sec:appendix:iwbench} provides implementation details.

As shown in Figure~\ref{fig:iwbench}, both fixed-weight and \textsc{Darr} training improve EA and LA over the base policy.
For \texttt{Qwen3-VL-8B}, \textsc{Darr} achieves $13.45\%$ EA and $7.08\%$ LA, exceeding fixed-weight training by $0.64$ and $0.32$ percentage points.
These results show that capabilities learned from our sketch-to-code data transfer to screenshot-conditioned webpage reconstruction, improving both element coverage and DOM ordering.
\FloatBarrier




\FloatBarrier

\section{Conclusion}
We presented \textsc{SketchFactory}, which couples data synthesis, evaluation, and training for sketch-to-code generation: it derives consistent training triplets from rendered webpages, releases $414$ human-drawn sketches as \textsc{SketchFactory-Bench}, and scores rendered pages with a vision-language judge along four interpretable dimensions instead of pixel-level similarity.
These dimension-wise scores drive \textsc{Darr}, which shifts reward weight toward the policy's currently weakest dimensions.
Across two benchmarks and two independent judges, \textsc{Darr} outperforms fixed-weight training in every setting. Our \texttt{DARR-Qwen3-8B} policy surpasses open-source models four to five times its size, and the gains carry over to screenshot-to-code reconstruction on IW-Bench.
Notably, it improves every dimension at once rather than trading weaker ones against stronger.
Since both reward and evaluation come from vision-language judges, the remaining headroom is bounded by what they can discriminate, making human studies and stronger evaluators natural next steps.

\subsection*{AI use statement}

In this work, we used generative AI tools to generate synthetic datasets.
Specifically, the \textsc{SketchFactory} pipeline uses a multimodal model to produce the textual requirement of each training triplet (Eq.~\eqref{eq:requirement}) and to perceptually filter reference webpages (Section~\ref{sec:method:factory}), and vision-language models serve as the judges that supply training rewards and evaluation scores (Section~\ref{sec:exp:setup}).
Additionally, we used generative AI tools to polish the writing of this paper, and we have reviewed and take responsibility for all such text.

\bibliography{refs}
\bibliographystyle{iclr2027_conference}

\newpage
\appendix
\section{VLM Judge Prompts}
\label{sec:appendix:judge-prompt}

The following prompts reproduce the text used by our shared judge implementation for both training rewards and offline visual evaluation.
The evaluation rubric follows Web2Code~\citep{yun2024web2code}.
The system message contains the system prompt below.
The user message contains the evaluation prompt followed by two images in order: the reference rendering and the generated rendering.
The judge returns ten comma-separated scores in the order listed in the prompt.
Scores $1$--$4$ are averaged to obtain $r_1$, scores $5$--$6$ to obtain $r_2$, and scores $7$--$9$ to obtain $r_3$; score $10$ gives $r_4$, as summarized in Table~\ref{tab:evaluation-dimensions}.
The overall evaluation score is the equally weighted mean of these four dimension scores.

\begin{table}[t]
\centering
\caption{Evaluation dimensions and their constituent criteria.}
\label{tab:evaluation-dimensions}
\small
\begin{tabular}{ll}
\toprule
Dimension & Evaluation criteria \\
\midrule
$r_1$ visual structure & layout, alignment, proportion, harmony \\
$r_2$ color \& aesthetic & color scheme, aesthetic resemblance \\
$r_3$ textual content & font, text match, numeric/special characters \\
$r_4$ user interface & UI consistency \\
\bottomrule
\end{tabular}
\end{table}

\subsection{System Prompt}
\begin{Verbatim}
You are an advanced AI model equipped with OCR and image processing capabilities, capable of analyzing visual elements in detail.
\end{Verbatim}

\subsection{Evaluation Prompt}
\begin{Verbatim}

Your task is to assess two webpage images and output a score between 0 and 10 for each of the following questions.
If the answer to a question is a definite YES, output a score of 10, signifying perfect similarity.
Conversely, a definite NO should yield a score of 0, indicating no similarity.
For answers that fall in between, assign a score accordingly, where a higher number indicates a greater degree of similarity. Only provide the numerical score for each question, without any additional text.
Example contexts are provided for clarity. Examples provide the idea, but you can output any number in 0-10
range accordingly. Only output a comma separated list containing 10 numbers. DO NOT give score of 10 for any category unless otherwise the two images are identical.

Layout Consistency (Score: 0-10): Does the placement of headers, footers, and sidebars match in both webpages? (e.g., A score of 10 for identical layouts, 5 for similar but not exact placements, and 0 for completely different layouts.)
Element Alignment (Score: 0-10): Are elements like images, buttons, and text boxes aligned similarly on both pages? (e.g., A score of 10 for perfectly aligned elements, 6 for slight misalignments, and 0 for major misalignments.)
Proportional Accuracy (Score: 0-10): Do the sizes and aspect ratios of images, buttons, and text boxes appear consistent across both pages? (e.g., A score of 10 for exact proportions, 4 for noticeable size differences, and 0 for drastic inconsistencies.)
Visual Harmony (Score: 0-10): Do both webpages exhibit a similar level of visual harmony and balance in their design? (e.g., A score of 10 for harmonious designs, 5 for some dissonance, and 0 for clashing designs.)

Color Scheme and Aesthetic Match (Score: 0-10): How closely do the color schemes of the two webpages align in terms of background and text colors? Evaluate the similarity in hues, saturation, and overall color aesthetics. (e.g., A score of 10 for perfectly matching color schemes, including identical hues and saturation levels, 6 for similar color palettes with minor variations, and 0 for starkly different color schemes that create entirely different visual impacts.)
Aesthetic Resemblance (Score: 0-10): Is the overall aesthetic appeal (modern, minimalistic, traditional, etc.) similar on both pages? (e.g., A score of 10 for identical aesthetics, 4 for somewhat similar but distinguishable styles, and 0 for completely different aesthetics.)

Font Characteristics and Consistency (Score: 0-10): Assess the degree of consistency in font attributes across both webpages. This includes not only the font type and size but also the nuances of font style (italic, bold) and weight (light, regular, bold). (e.g., A score of 10 for complete uniformity in font type, size, style, and weight across both pages, 5 for consistency in font type and size but variations in style or weight, and 0 for wide disparities in font type, size, style, or weight, leading to a distinctly different textual appearance.)
Textual Content Match (Score: 0-10): Do the words and sentences match between the two webpages? (e.g., A score of 10 for identical text, 5 for some similar paragraphs or sections, and 0 for completely different textual content.)
Numeric and Special Character Accuracy (Score: 0-10): Are numbers, dates, and special characters (like email addresses) consistent between the two pages? (e.g., A score of 10 for exact matches, 6 for minor discrepancies, and 0 for major differences.)

User Interface Consistency (Score: 0-10): Do the user interface elements (like menus, buttons, and forms) on both pages share a similar design language and appearance? (e.g., A score of 10 for identical UI elements, 6 for slight design variations, and 0 for completely different UI designs.)
\end{Verbatim}

\section{Experimental Configurations}
\label{sec:appendix:training-config}

\subsection{Training}

\begin{table}[h]
\centering
\caption{Training configurations used for both policy backbones.}
\label{tab:training-configurations}
\small
\begin{tabular}{ll}
\toprule
Configuration & Value \\
\midrule
Rollout group size & $8$ \\
Training batch size & $128$ \\
Mini-batch size & $32$ \\
Learning rate & $5\times10^{-7}$ \\
Learning-rate schedule & Cosine decay \\
Warmup ratio & $3\%$ \\
KL coefficient & $0.01$ \\
Maximum prompt length & $16{,}384$ tokens \\
Maximum response length & $8{,}192$ tokens \\
\textsc{Darr} EMA coefficient $\rho$ & $0.95$ \\
\textsc{Darr} temperature $T$ & $0.3$ \\
\bottomrule
\end{tabular}
\end{table}

\subsection{Sketch Synthesis and Inference}

Sketch synthesis uses Canny edge detection~\citep{canny1986} and headless Chromium rendering.
For a text line of height $h$, the sinusoidal placeholder parameters adapt to the line height as specified in Table~\ref{tab:synthesis-inference-configurations}.
During inference, each model uses its default sampling parameters; we apply neither model-specific decoding adjustments nor retries for unsuccessful generations.

\begin{table}[h]
\centering
\caption{Sketch-synthesis and inference configurations.}
\label{tab:synthesis-inference-configurations}
\small
\begin{tabular}{ll}
\toprule
Configuration & Value \\
\midrule
Canny thresholds & $(50,150)$ \\
Rendering viewport width & $1280$ pixels \\
Placeholder amplitude & $\max(2,0.22h)$ pixels \\
Placeholder wavelength & $\max(8,1.1h)$ pixels \\
Placeholder stroke width & $\min(\max(1,0.12h),8)$ pixels \\
Inference sampling parameters & Model defaults \\
Maximum response length & $8{,}192$ tokens \\
Model-specific decoding tuning & None \\
Retry on unsuccessful generation & No \\
\bottomrule
\end{tabular}
\end{table}

\section{Statistical Significance Analysis}
\label{sec:appendix:significance}

We assess the statistical reliability of the improvements from fixed-weight
GRPO to \textsc{Darr} for both policy backbones using the paired per-sample
overall scores underlying Tables~\ref{tab:main-qwen} and~\ref{tab:main-glm}.
To obtain one judge-robust score per prediction, we first average the
Qwen3.6-27B and GLM-4.6V overall scores for each sample with equal weight.
Because multiple sketches can correspond to the same reference webpage, we
use the reference webpage as the resampling cluster: \textsc{SketchFactory-Bench}
contains $414$ sketch--webpage pairs from $348$ webpages, and Sketch2Code
contains $731$ pairs from $484$ webpages.
For each benchmark, we apply a two-sided paired cluster sign-flip randomization
test to the difference between the judge-averaged \textsc{Darr} and
fixed-weight scores.
We estimate $95\%$ confidence intervals using a webpage-cluster bootstrap and
apply Holm correction jointly over the four backbone--benchmark comparisons.
The tests use $500{,}000$ randomization samples and $100{,}000$ bootstrap
samples.

\begin{table}[t]
\centering
\caption{Paired significance analysis of \textsc{Darr} versus fixed-weight
GRPO after averaging the two judges' per-sample scores.
$\Delta$ denotes the mean paired improvement (\textsc{Darr} minus Fixed).
Confidence intervals and tests cluster sketches by their reference webpage.
$p_{\mathrm{Holm}}$ is corrected jointly over all four comparisons.}
\label{tab:combined-judge-significance}
\small
\setlength{\tabcolsep}{3.8pt}
\begin{tabular}{llrrrrl}
\toprule
Backbone & Benchmark & Fixed & \textsc{Darr} & $\Delta$ & $95\%$ CI &
$p_{\mathrm{Holm}}$ \\
\midrule
\multirow{2}{*}{Qwen2.5-VL-7B}
& \textsc{SketchFactory-Bench} & 5.66 & 5.91 & +0.26 &
$[0.13,\,0.39]$ & $<0.001$ \\
& Sketch2Code & 6.36 & 6.60 & +0.25 &
$[0.16,\,0.33]$ & $<0.001$ \\
\midrule
\multirow{2}{*}{Qwen3-VL-8B}
& \textsc{SketchFactory-Bench} & 6.04 & 6.39 & +0.35 &
$[0.15,\,0.55]$ & 0.0015 \\
& Sketch2Code & 6.73 & 6.82 & +0.09 &
$[0.01,\,0.17]$ & 0.023 \\
\bottomrule
\end{tabular}
\end{table}

\textsc{Darr} has a positive mean advantage for both backbones on both
benchmarks.
After combining the two independent judges, all four improvements are
statistically significant after Holm correction.
For Qwen2.5-VL-7B, the judge-averaged gains are $0.26$ points on
\textsc{SketchFactory-Bench} and $0.25$ points on Sketch2Code.
For Qwen3-VL-8B, the larger gain on \textsc{SketchFactory-Bench} is reflected
in its wider separation from zero, whereas the smaller Sketch2Code gain
remains positive with a confidence interval whose lower endpoint is close to
zero.

\section{IW-Bench Evaluation Implementation}
\label{sec:appendix:iwbench}

The supplementary screenshot-to-code experiment uses the $1{,}702$ samples in the downloaded IW-Bench V2 archive, rather than the $1{,}200$ samples described for the original benchmark.
All reported numbers are computed locally from the same sample manifest and evaluation implementation.
The evaluator follows IW-Bench's element-matching and DOM-order subsequence definitions, with a matching threshold of $0.9$.
It compares element tags, direct text, attributes, styles, JavaScript bindings, and child tags.
For scalable evaluation, reference DOM serialization is cached and wrapper removal uses the local fast simplification procedure.
Serialization is capped at $5{,}000$ elements; direct-text fields longer than $2{,}048$ characters are represented by their first and last $1{,}024$ characters for text similarity.
The local serializer uses empty style dictionaries to reproduce the style contribution of the upstream serializer's numeric-key representation.
The evaluator supports static HTML parsing as a fallback when browser serialization fails.
Thus, the reported comparisons use a common local adaptation of the benchmark evaluator.

The original archived evaluation covers $27$ models, each with $1{,}702$ scored samples; we additionally evaluate the two \textsc{Darr} checkpoints using the same generation and metric protocol.
We verify the aggregate scores by retaining the latest record for each sample ID and recomputing the arithmetic mean from the per-sample records.
The main transfer table reports open-source base models in the $7$B--$8$B range together with the Base, fixed-weight GRPO, and \textsc{Darr} variants of our two policy backbones.
All six Qwen variants have complete predictions and metric records for all $1{,}702$ samples.
The experiment evaluates whether capabilities learned through sketch-to-code training transfer to screenshot-conditioned webpage reconstruction.

\section{Benchmark Comparison with Sketch2Code}
\label{sec:appendix:cases}

\newcommand{\casecell}[1]{%
  \parbox[c][2.95cm][c]{0.315\linewidth}{\centering
    \includegraphics[width=\linewidth,height=2.8cm,keepaspectratio]{#1}}}
\newcommand{\caselabel}[1]{\parbox[c]{0.315\linewidth}{\centering\scriptsize #1}}
\newcommand{\pairfour}[1]{%
  \parbox[c][3.05cm][c]{0.40\linewidth}{\centering
    \includegraphics[width=\linewidth,height=2.97cm,keepaspectratio]{#1}}}
\newcommand{\pairlabel}[1]{\parbox[c]{0.40\linewidth}{\centering\scriptsize #1}}

\begin{figure}[t]
  \centering
  \setlength{\tabcolsep}{1.5pt}
  \begin{tabular}{@{}ccc@{}}
  \caselabel{Reference (page ID)} & \caselabel{First sketch (sample ID)} & \caselabel{Second sketch (sample ID)} \\[2pt]
  \casecell{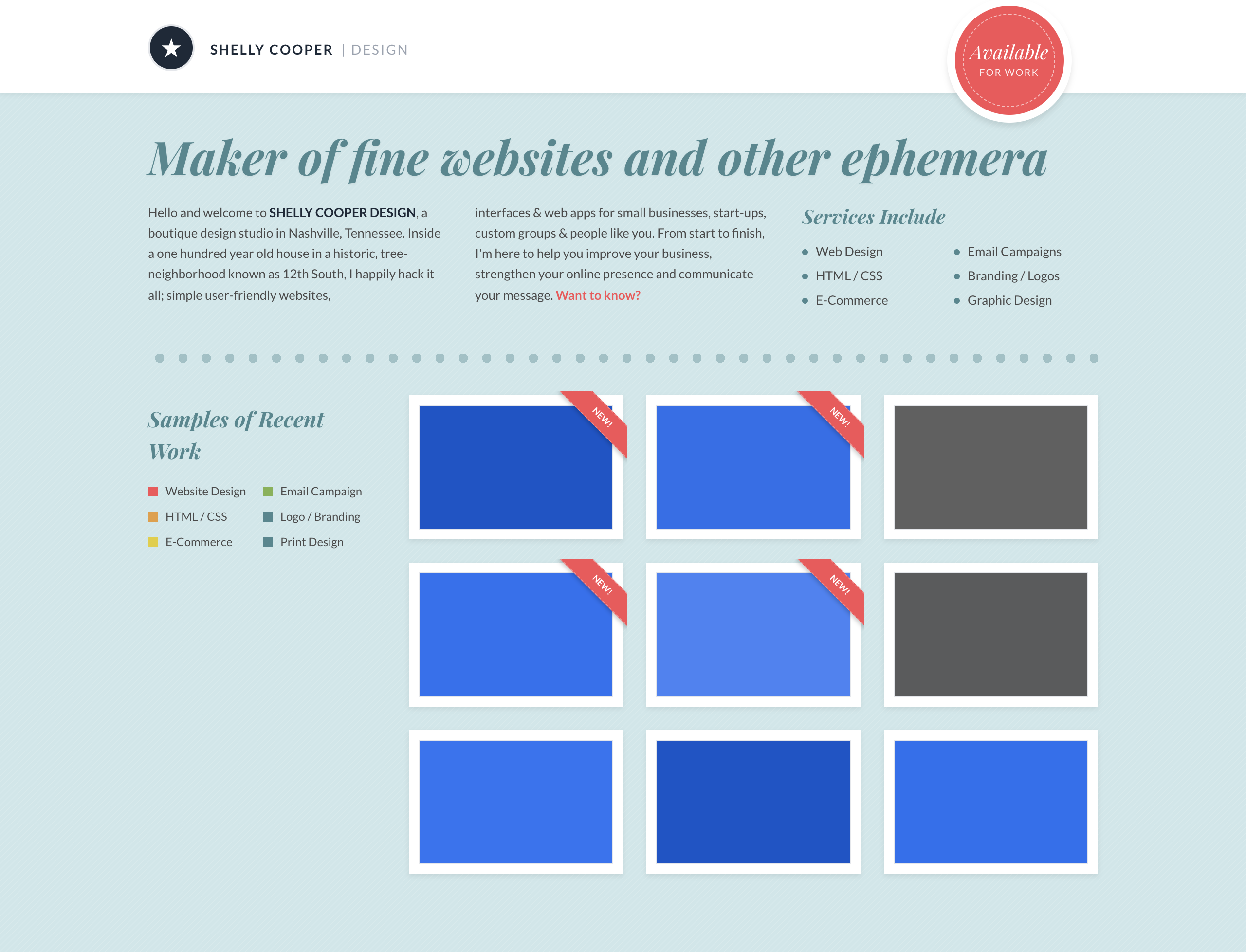} & \casecell{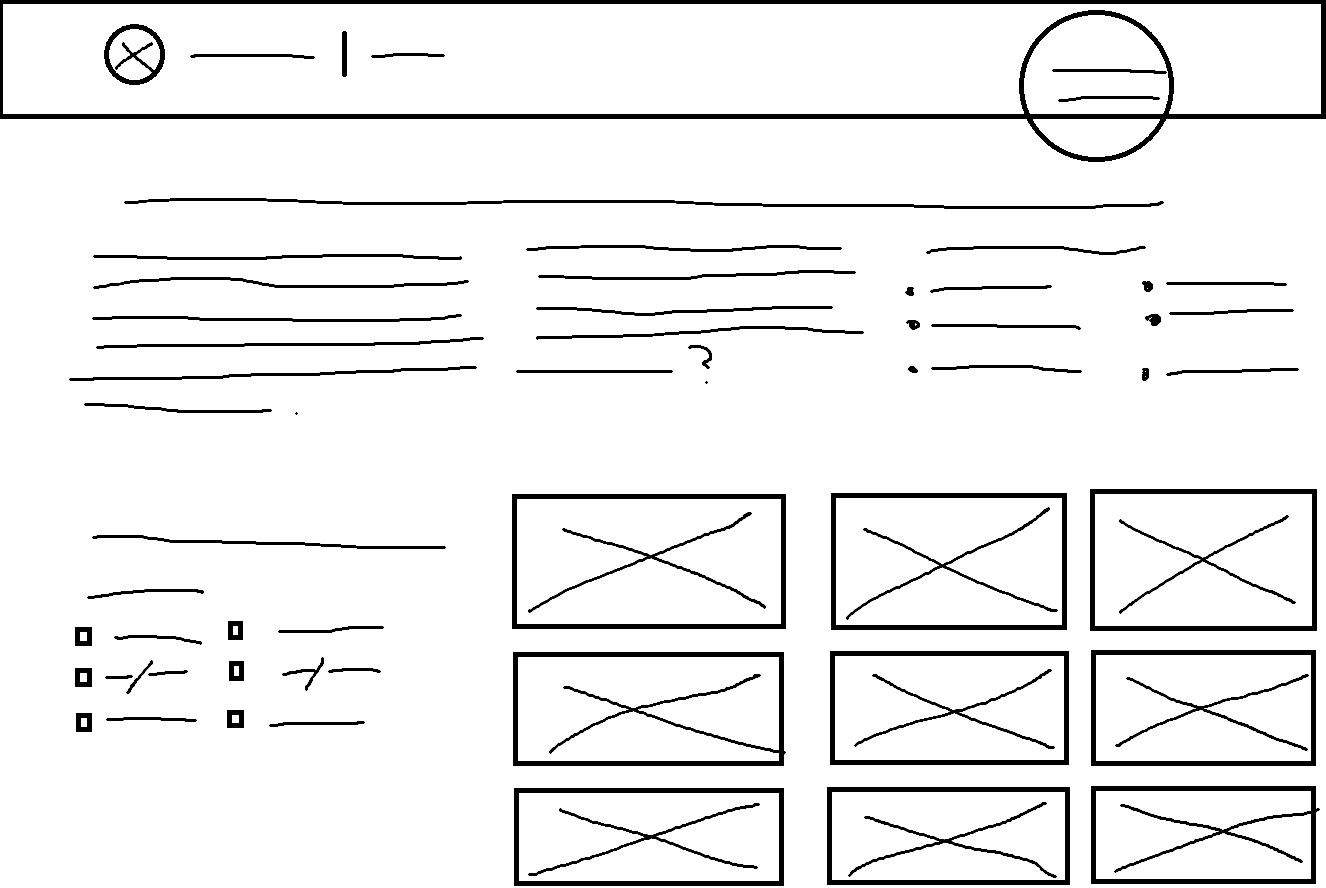} & \casecell{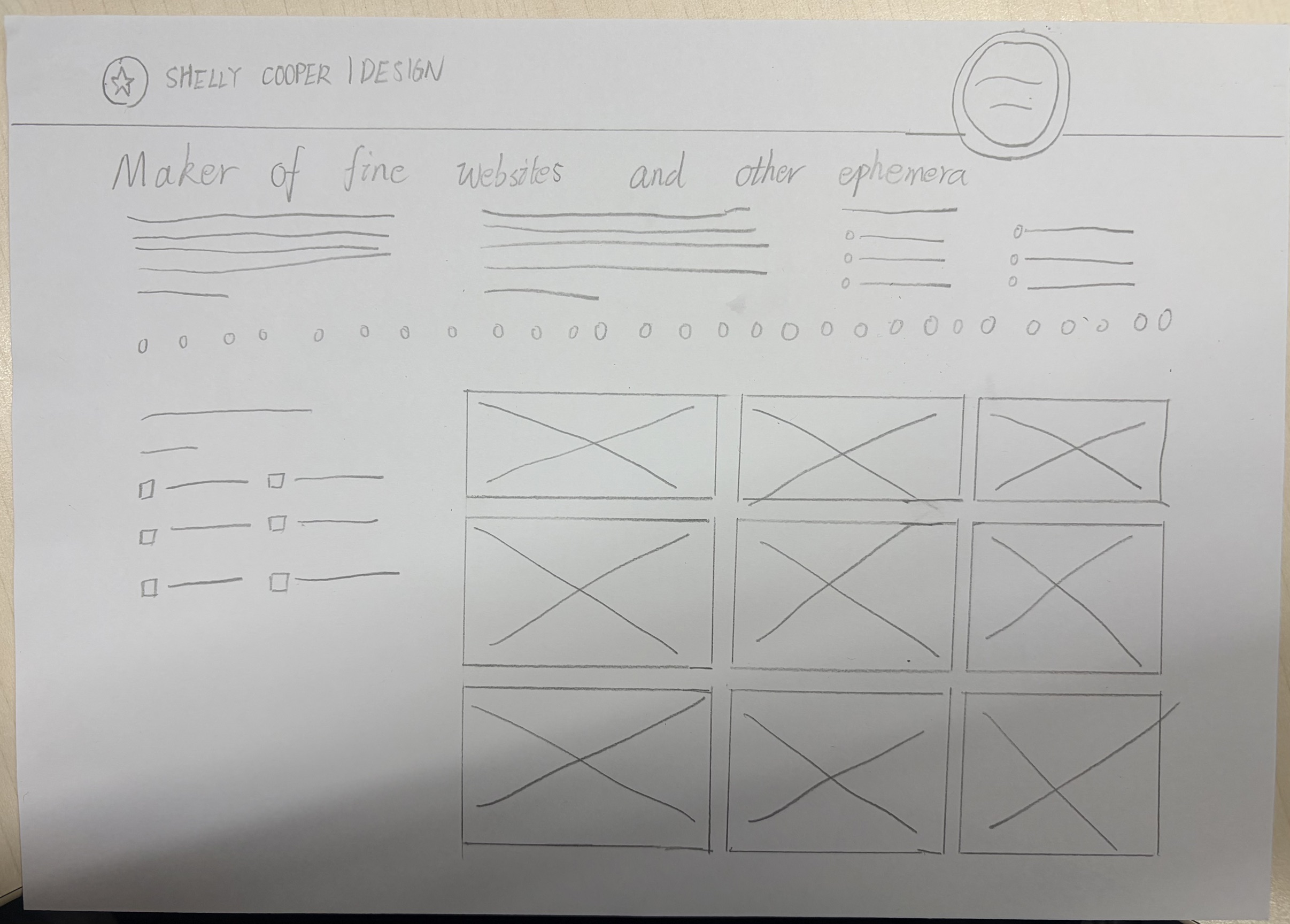} \\[1pt]
  \caselabel{(a) \texttt{0341}: 9 assets} & \caselabel{\texttt{0341}: digital, straight rules} & \caselabel{\texttt{0342}: graphite, handwritten title} \\[5pt]
  \casecell{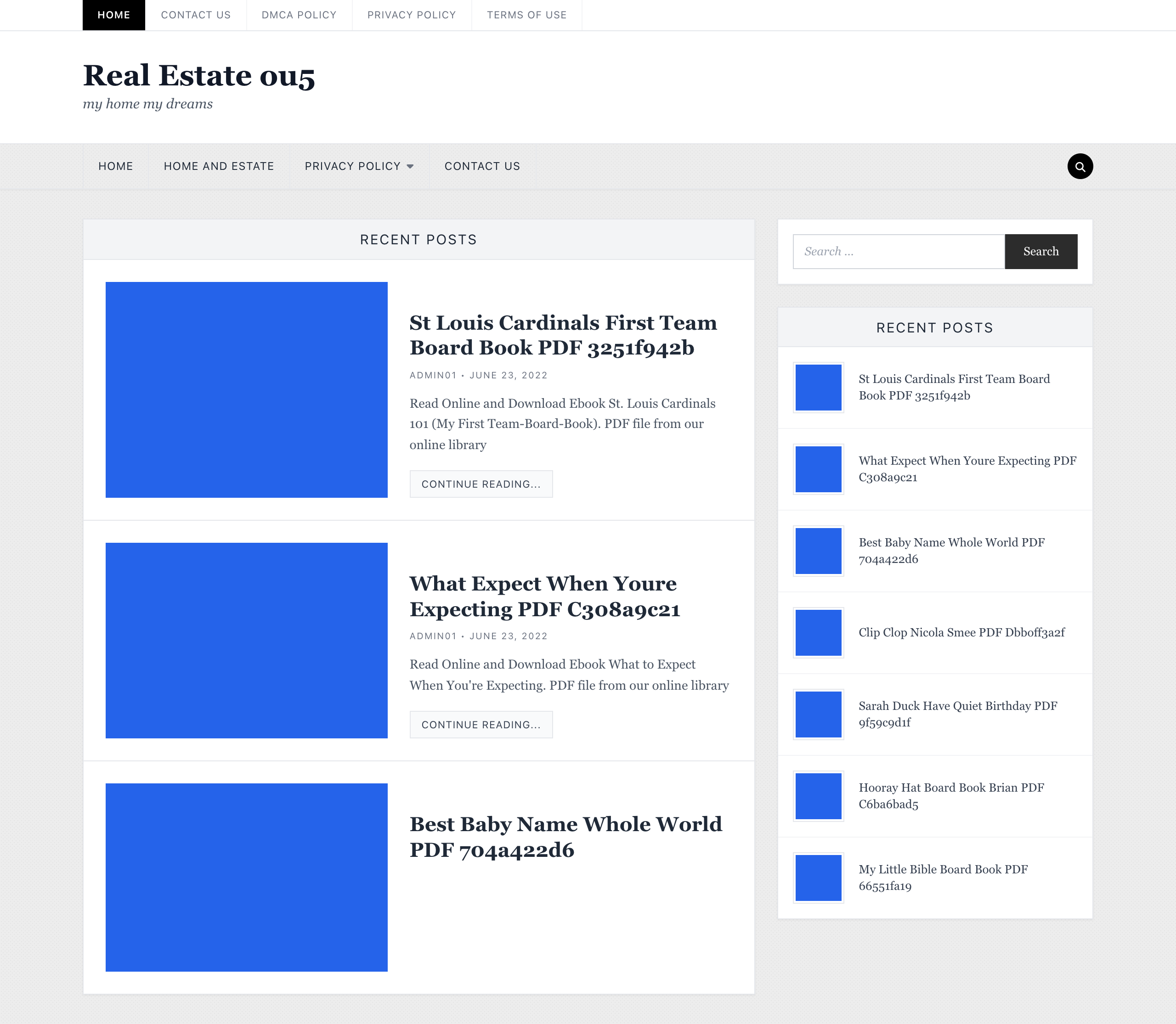} & \casecell{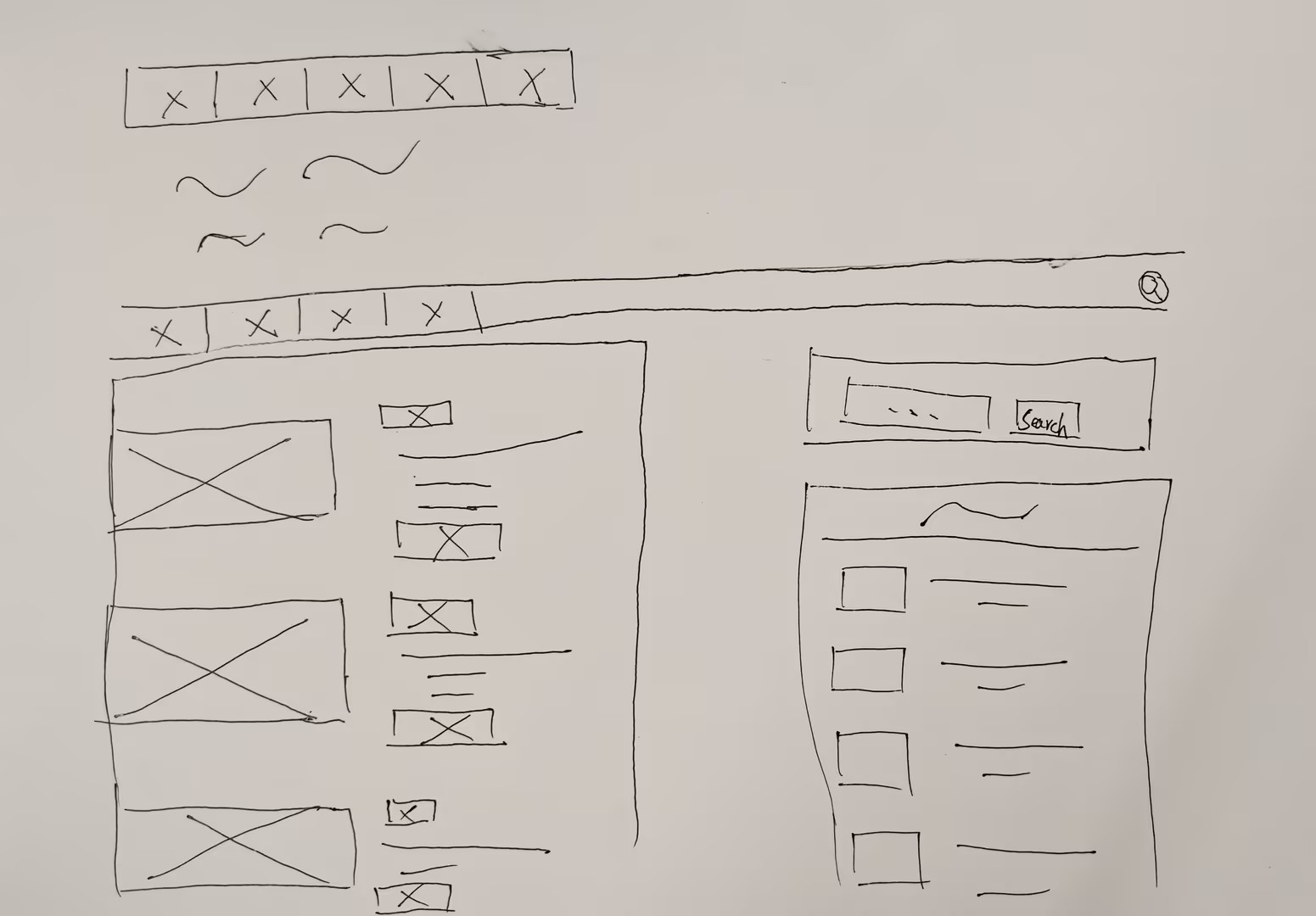} & \casecell{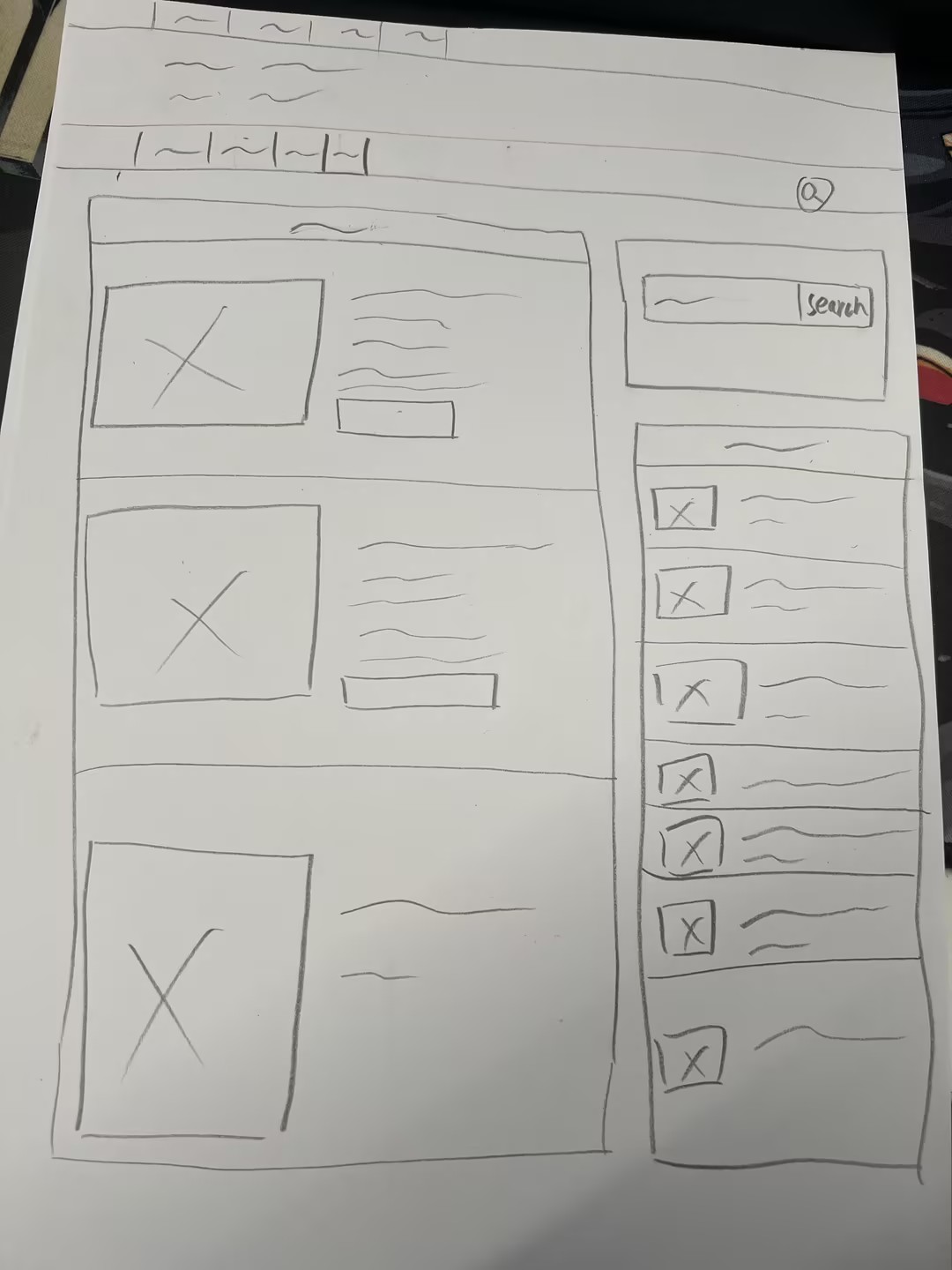} \\[1pt]
  \caselabel{(b) \texttt{0374}: 9 assets} & \caselabel{\texttt{0374}: ink, landscape capture} & \caselabel{\texttt{0375}: graphite, portrait capture} \\[5pt]
  \casecell{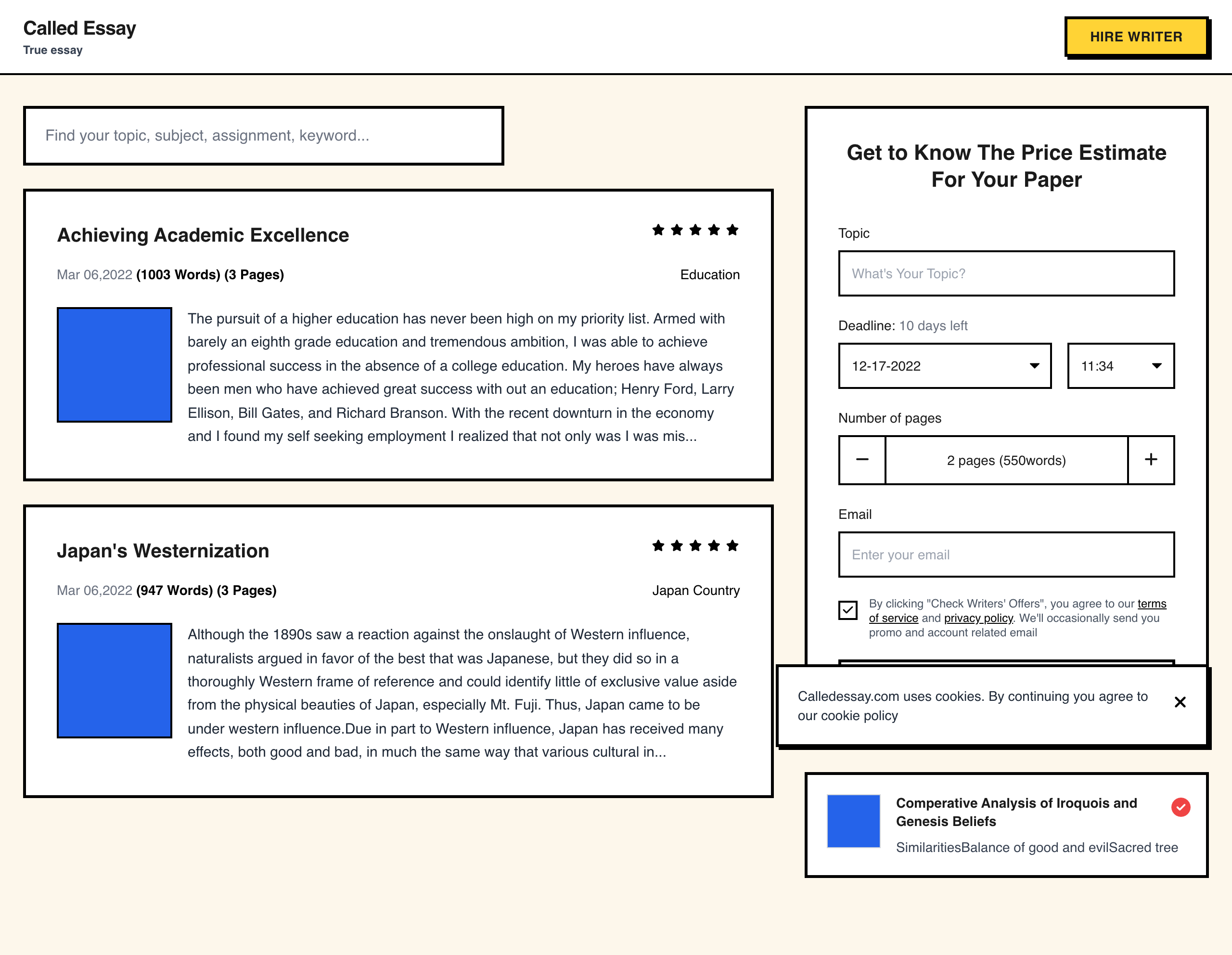} & \casecell{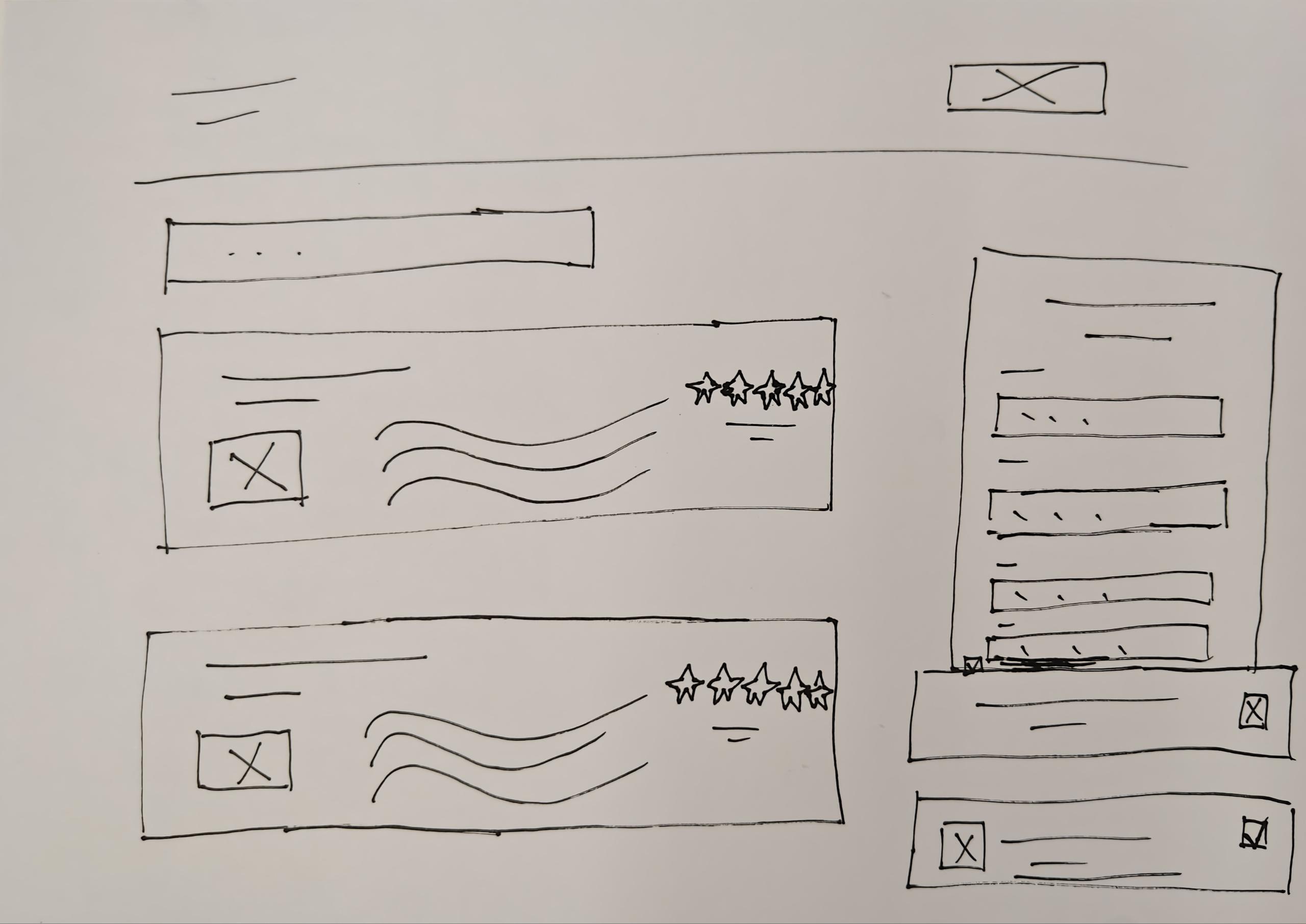} & \casecell{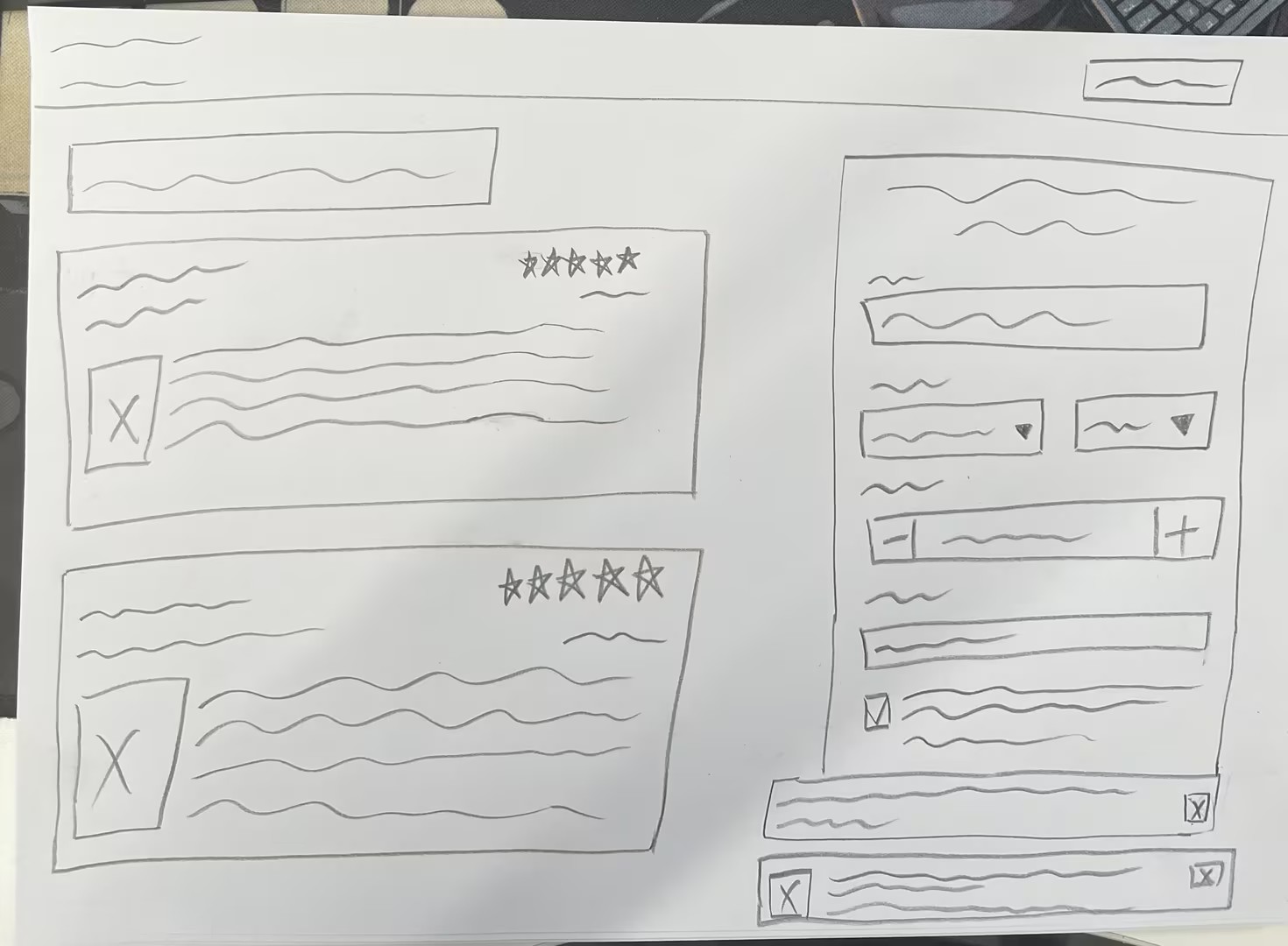} \\[1pt]
  \caselabel{(c) \texttt{0010}: 3 assets} & \caselabel{\texttt{0010}: ink, straight text rules} & \caselabel{\texttt{0011}: graphite, wavy text lines} \\
  \end{tabular}
  \caption{Three doubly annotated pages from \textsc{SketchFactory-Bench}.
  Each row shows one reference page and the two independent sketches drawn for it.
  The pairs differ in medium, in capture geometry, and in how much interface detail the annotator commits: in (a) one annotator works in a drawing tool while the other writes the page title out by hand; in (b) the same layout is captured once in landscape and once in portrait; in (c) one annotator denotes text with straight rules and the other with squiggles, and only the second draws the quantity stepper and the dropdown carets.
  The left column shows the released reference screenshots; the blue regions mark image placeholders.}
  \label{fig:cases-ours}
  \end{figure}

  \begin{figure}[t]
  \centering
  \setlength{\tabcolsep}{1.5pt}
  \begin{tabular}{@{}c@{\hskip 16pt}c@{}}
  \pairlabel{reference page} & \pairlabel{sketch} \\[2pt]
  \pairfour{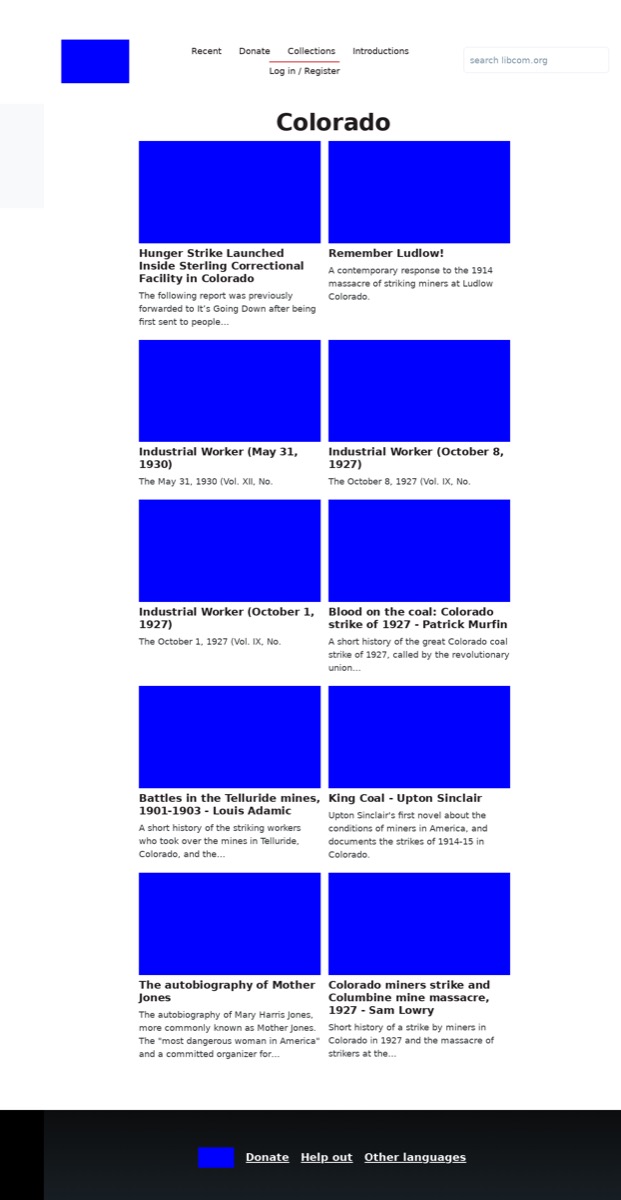} & \pairfour{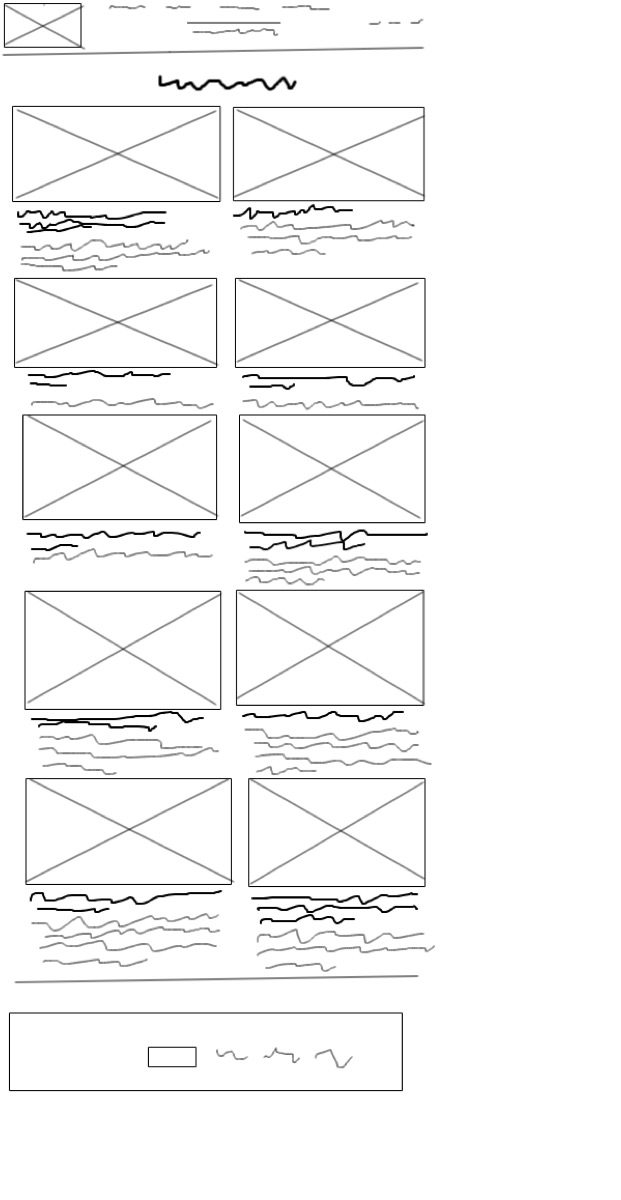} \\[1pt]
  \pairlabel{(a) id \texttt{17632}, all images are the placeholder} & \pairlabel{$600\times1158$} \\[5pt]
  \pairfour{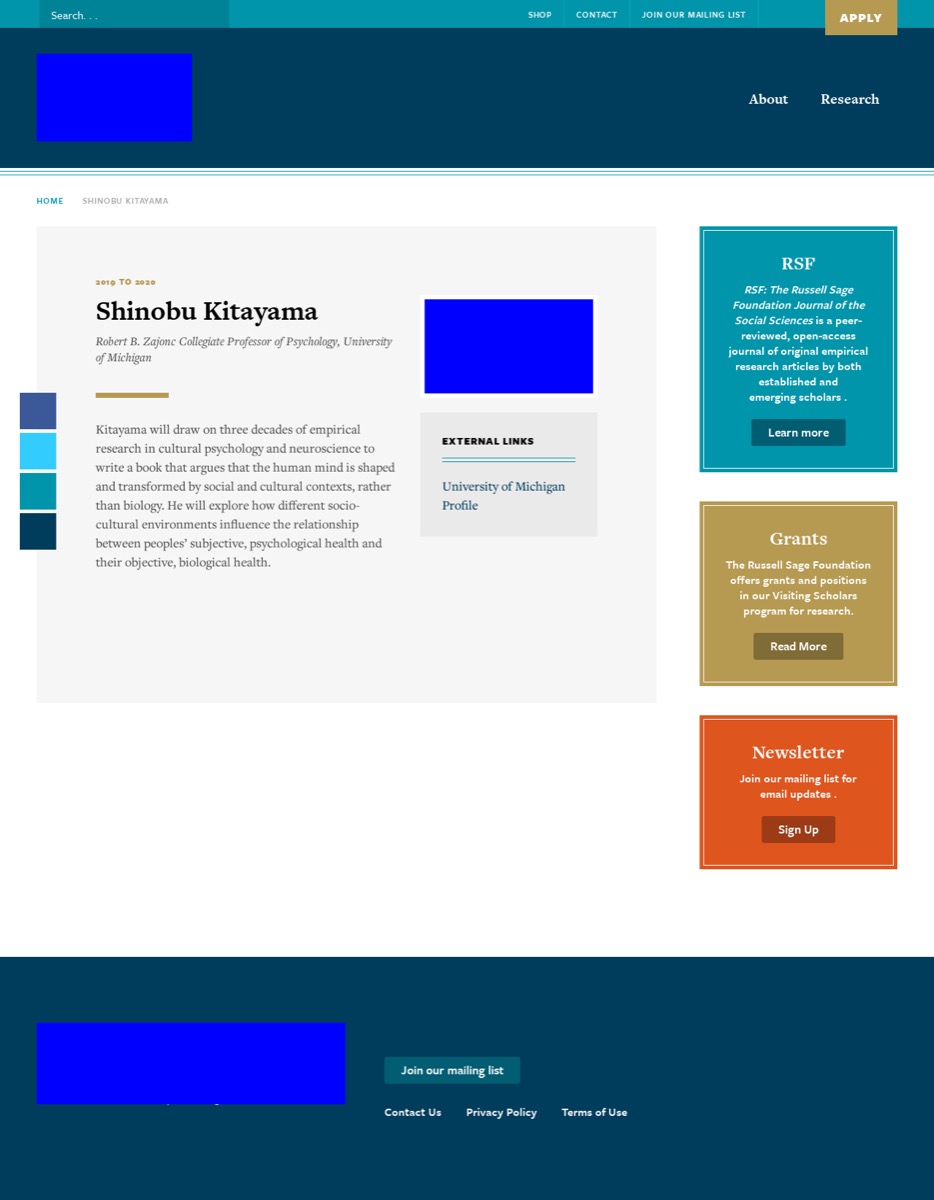} & \pairfour{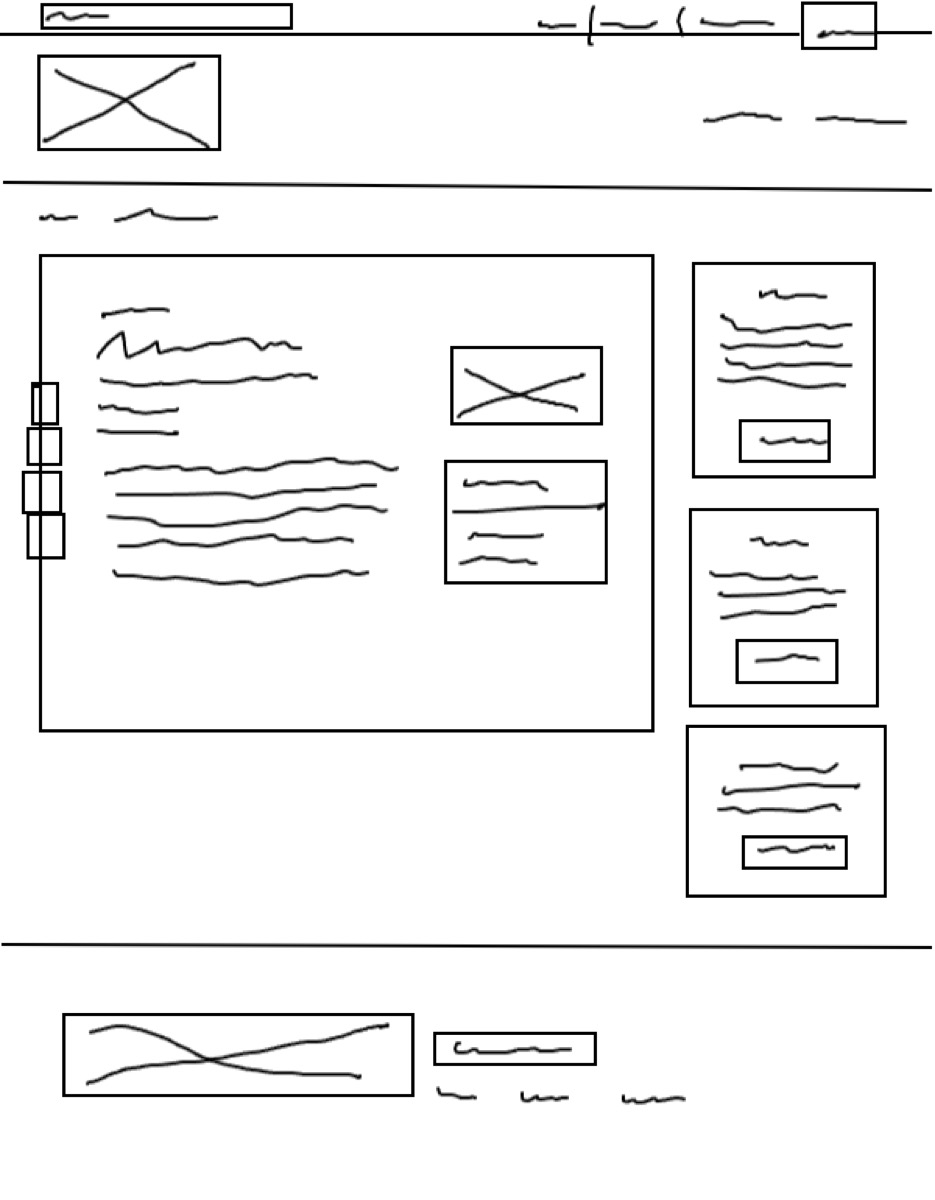} \\[1pt]
  \pairlabel{(b) id \texttt{12980}} & \pairlabel{$600\times770$} \\[5pt]
  \pairfour{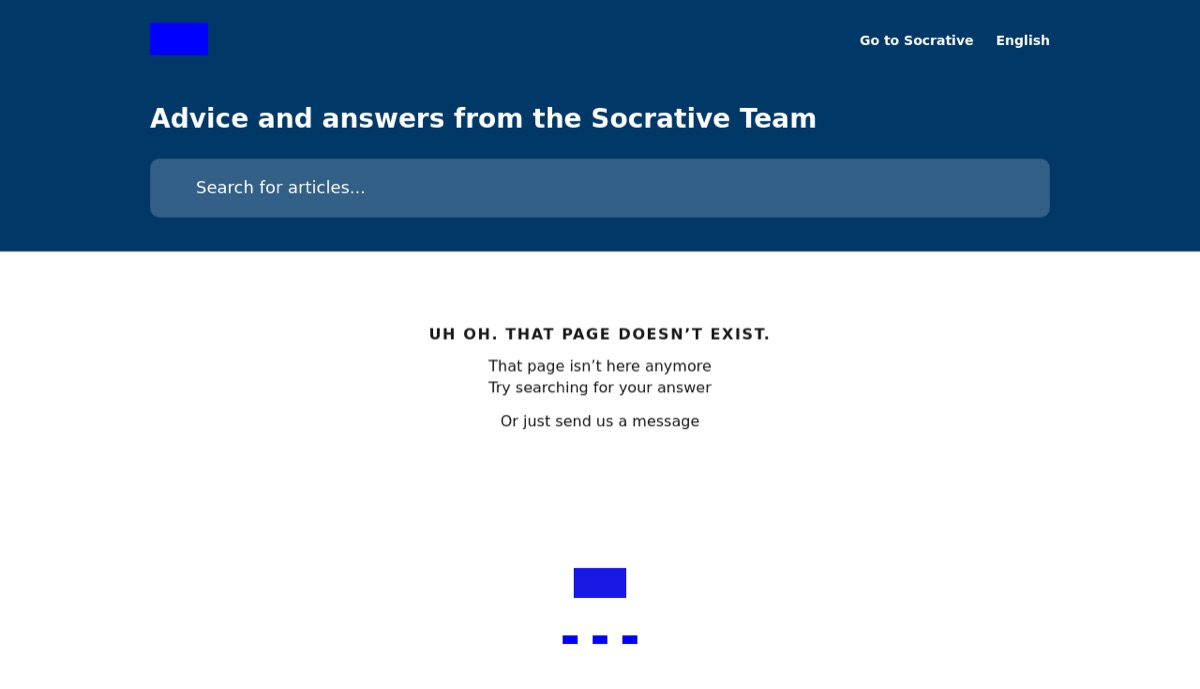} & \pairfour{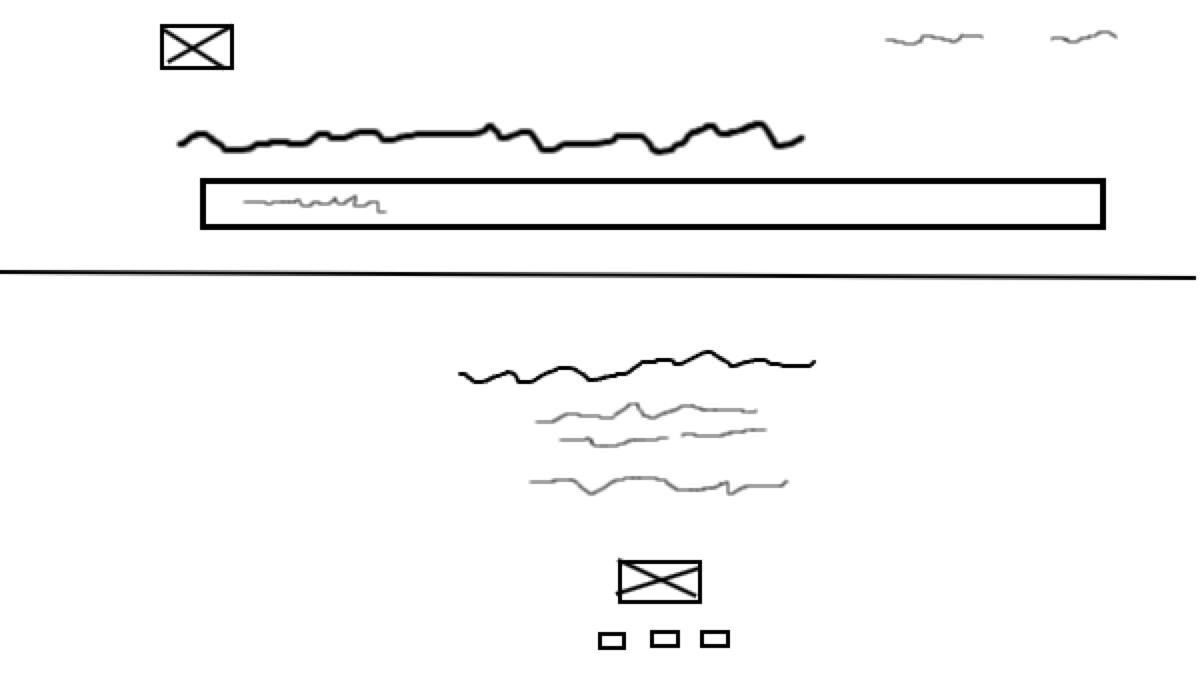} \\[1pt]
  \pairlabel{(c) id \texttt{391}} & \pairlabel{$600\times344$} \\
  \end{tabular}
  \caption{Three samples from Sketch2Code.
  Every sketch is delivered on a uniform $600$\,px-wide canvas with axis-aligned boxes and no capture artefacts.
  In the reference pages, each image is replaced by the same blue \texttt{rick.jpg} placeholder, a convention inherited from \citet{si2025design2code}, so the target code repeats one fixed path instead of naming distinct asset files.}
  \label{fig:cases-s2c}
  \end{figure}

This appendix compares the inputs of \textsc{SketchFactory-Bench} with those of Sketch2Code~\citep{li2025sketch2code}, the external benchmark used in Section~\ref{sec:exp:main}.
Figures~\ref{fig:cases-ours} and~\ref{fig:cases-s2c} show three samples from each benchmark.

\paragraph{Sketch appearance.}
Our sketches are collected as image files rather than through a drawing interface, which leaves both the medium and the capture to the annotator.
The photographs carry desk backgrounds, oblique lighting, and shadow gradients, and at least one page was photographed upside down, while the software-drawn sketches include one laid out on a dark canvas.
Resolution is correspondingly unconstrained, spanning $540$ to $9411$\,px in width over $141$ distinct values, with $63\%$ portrait and $37\%$ landscape.
Sketch2Code instead presents every one of its $731$ sketches at exactly $600$\,px wide.
The drawing vocabulary varies as well: both benchmarks mark images with crossed boxes, but our annotators denote text by straight rules, sinusoidal squiggles, or literal handwritten words, and draw interface affordances such as search fields and magnifier icons at their own discretion.
Because $66$ of our pages carry two independent sketches, this variation is observable within a fixed layout rather than confounded with it.

\paragraph{Asset references.}
In Sketch2Code, $96.1\%$ of its $484$ pages have no genuine image reference; image slots reuse a single placeholder path. In the original \textsc{SketchFactory-Bench}, $81.0\%$ of pages had image assets, with an average of $4.54$ assets per page. The released benchmark retains separate filenames rather than a single shared path.
We replaced each local image asset with a solid blue placeholder of the same width, height, and file format. For external photos of unknown height, we used square placeholders at the specified width. The reported experiments used the original benchmark.

\end{document}